\def\withsupp{}
\documentclass[10pt,twocolumn,letterpaper]{article}

\usepackage[pagenumbers]{cvpr}

\usepackage{cuted}    %
\usepackage{currfile}
\usepackage{caption}

\usepackage{graphicx}
\usepackage{amsmath}
\usepackage{amssymb}
\usepackage{booktabs}
\usepackage{multirow}
\usepackage{xspace}
\usepackage{tikz}
\usetikzlibrary{positioning,arrows.meta,fit,calc}

\newcommand{\lewm}{LeWM\xspace}
\newcommand{\sfa}{SFA\xspace}
\newcommand{\Off}{\textsc{Off}\xspace}
\newcommand{\Pthree}{\textsc{P3}\xspace}
\newcommand{\Pten}{\textsc{P10}\xspace}
\newcommand{\Cross}{\textsc{Cross}\xspace}
\newcommand{\Far}{\textsc{Far}\xspace}
\newcommand{\pp}{pp\xspace} %
\newcommand{\codeurl}{\href{https://github.com/rzh-98/planning-from-imitation}{\nolinkurl{https://github.com/}\allowbreak\mbox{\nolinkurl{rzh-98/planning-from-imitation}}}}

\ifdefined\withsupp
  \usepackage{algorithm}
  \usepackage{algpseudocode}
  \algrenewcommand\algorithmicrequire{\textbf{Input:}}
  \algrenewcommand{\algorithmiccomment}[1]{\hfill$\triangleright$\,{\footnotesize #1}}
\fi

\definecolor{cvprblue}{rgb}{0.21,0.49,0.74}
\usepackage[pagebackref,breaklinks,colorlinks,allcolors=cvprblue]{hyperref}
\hypersetup{pdftitle={Planning from Imitation: Slow Features and On-Policy Data for JEPA World Models},
  pdfauthor={Zihao Ren, Shuyuan Zhu, Feiyu Chen, Yajun Qiu, Jinyu Qiu, Jiamu Hu, Zihao Wang, Wanmin Wu}}

\title{Planning from Imitation:\\Slow Features and On-Policy Data for JEPA World Models}

\author{Zihao Ren \qquad Shuyuan Zhu\textsuperscript{\dag} \qquad Feiyu Chen \qquad Yajun Qiu\\
Jinyu Qiu \qquad Jiamu Hu \qquad Zihao Wang \qquad Wanmin Wu\\[4pt]
University of Electronic Science and Technology of China\\
{\tt\small eezsy@uestc.edu.cn}}

\begin{document}
\twocolumn[{%
\renewcommand\twocolumn[1][]{#1}%
\maketitle
\begin{center}
  \centering
  \captionsetup{type=figure}
  \includegraphics[width=\textwidth]{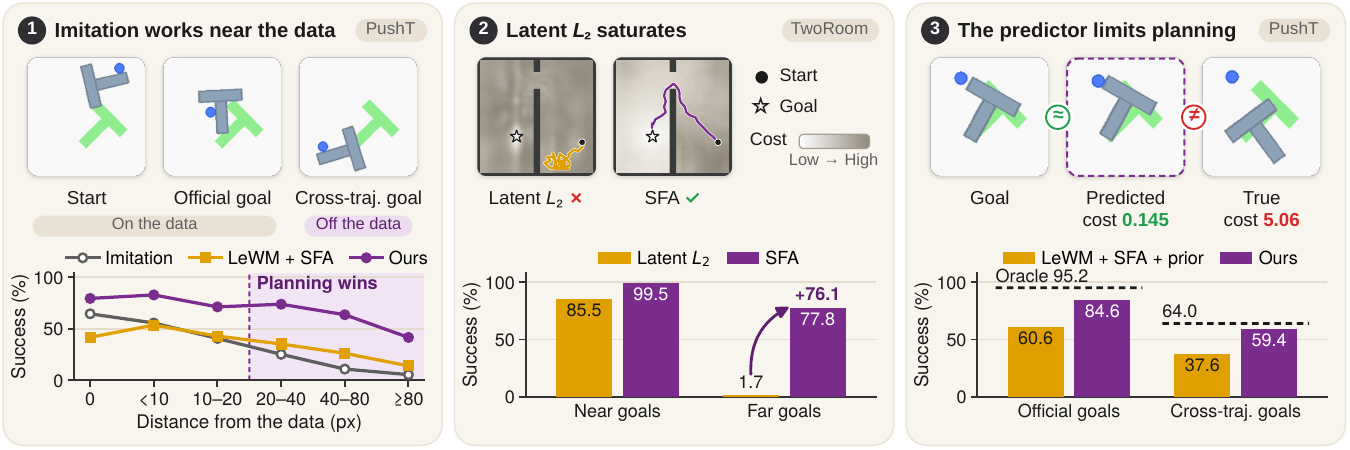}%
  \captionof{figure}{\textbf{Three findings on planning with a JEPA world model.}
  (1)~PushT: imitation outperforms planning with the \lewm predictor on the training trajectories and falls behind beyond about 20 pixels from them; Ours is above both (\cref{sec:protocol}).
  (2)~TwoRoom: latent $L_2$ fails on far goals, and the slow-feature cost (\sfa) reaches them; maps: cost to the goal and executed path (\cref{sec:saturation}).
  (3)~PushT: when CEM starts from the imitation policy (the prior), the predictor limits planning; a selected plan reaches the goal in prediction (nearest training frame) but not in the simulator. Dashed: the simulator as an oracle predictor (\cref{sec:predictor}).}
  \label{fig:teaser}
\end{center}%
\vspace{0.6em}}]

{\renewcommand{\thefootnote}{\dag}\footnotetext{Corresponding author.}}
\begin{abstract}
Joint-embedding predictive architecture (JEPA) world models learn latent dynamics from offline trajectories without reconstruction, and reach a goal by searching for actions whose predicted embedding approaches the goal embedding.
However, the same trajectories can also train a goal-conditioned imitation policy without search, and the standard protocol does not show in which cases planning outperforms such a policy.
In experiments with LeWM on four tasks, we observe that imitation can outperform the planner by a wide margin under this protocol, in which the start and the goal lie on one training trajectory; on PushT, both fail on most episodes once the goal is taken from another trajectory, where planning is expected to help.
We attribute these failures to two problems: the latent $L_2$ distance saturates beyond a short range and provides no search direction toward distant goals, and the learned predictor is optimistic about the plans that the search selects.
To address both problems, we propose Planning from Imitation, a planner that initializes its search from the imitation policy, scores plans with a closed-form slow-feature distance on the frozen latent, and refines its predictor and policy on its own trajectories.
At the planning cost of LeWM, it solves 84.6\% of official and 59.4\% of cross-trajectory goals on PushT, against 69.8\% and 8.2\% for imitation trained on the same data; it outperforms imitation in every PushT setting and is the best planner in every PushT and Cube setting.
Code is available at \codeurl.
\end{abstract}

\section{Introduction}
\label{sec:intro}

World models that predict in a learned latent space avoid pixel reconstruction and let an agent plan in representation space~\cite{ha2018worldmodels,hafner2019planet,lecun2022path}.
World models with a joint-embedding predictive architecture (JEPA) follow this route~\cite{zhou2025dinowm,sobal2025pldm,assran2025vjepa2}: an encoder embeds the observations, a predictor rolls the embedding forward under candidate actions, and a planner searches for the actions whose predicted embedding ends closest to the embedding of a goal image.
LeWM~\cite{maes2026lewm} is a lightweight instance. It trains the encoder and the predictor end to end with a prediction loss and the SIGReg regularizer~\cite{balestriero2025lejepa}, and it plans with the cross-entropy method (CEM)~\cite{deboer2005cem} on the latent $L_2$ distance to the goal.

These models are trained on offline trajectories, and the standard protocol takes both the start and the goal of an evaluation episode from one training trajectory.
For such pairs, the same trajectories can also train a goal-conditioned policy by imitation, which requires neither a predictor nor a search.
Planning is therefore justified only where it outperforms imitation, in particular for starts and goals that no training trajectory connects, and the standard protocol does not evaluate this case.
In this paper, we investigate when planning with a JEPA world model outperforms imitation of its own training data, and what the planner requires to do so.
We study \lewm on four tasks and vary one factor at a time: the start and the goal, the planning cost, and the predictor, which we replace with the simulator.

\begin{figure*}[t]
  \centering
  \includegraphics[width=\textwidth]{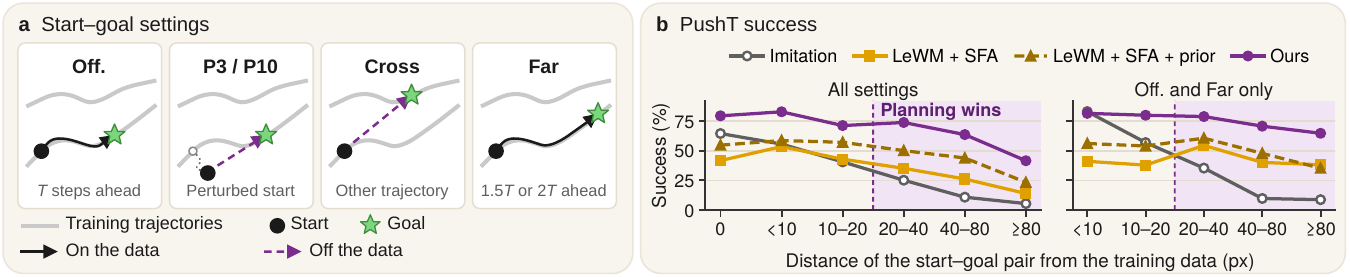}
  \caption{\textbf{Imitation works near the training trajectories.}
  (a)~The five start--goal settings (\cref{sec:setup}).
  (b)~PushT success against the distance of the start--goal pair from the training trajectories (2500 episodes; supplementary). Left: all settings; \Off and \Far lie at 0. Right: \Off and \Far, by distance to the other trajectories. Shaded: \lewm + \sfa is significantly above imitation. Ours: \cref{sec:method}.}
  \label{fig:coverage}
\end{figure*}

We first observe that the standard protocol favors imitation (\cref{fig:teaser}).
On Cube, a small goal-conditioned imitation policy solves 98.4\% of the official episodes and the \lewm planner only 65.2\%; on PushT, with goals 50 instead of 25 steps ahead, the two solve 70.2\% and 42.8\% (\cref{tab:main}).
This advantage is limited to the training trajectories (\cref{fig:coverage}).
For goals from another trajectory, imitation solves only 8.0\% of the PushT episodes.
Planning is expected to help in this regime, because a world model can evaluate action sequences that the data do not contain.
However, the \lewm planner solves only 12.2\% of these episodes.
Planning can outperform imitation off the training trajectories only if two conditions hold: the cost must rank states that are far from the goal, and the predictor must be accurate for action sequences outside the data.
Our analysis (\cref{sec:analysis}) shows that neither holds.

The first problem is the planning cost: the latent $L_2$ distance is uninformative for distant goals.
On TwoRoom, the agent position is linearly decodable from the latent ($R^2=0.99$), yet the latent $L_2$ distance reaches 90\% of its maximum within 30 pixels, whereas far goals are 175--250 pixels away.
For such goals the cost is nearly flat over the candidate plans: the planner can refine plans that already end near the goal, but it cannot direct the search toward goals beyond this range.
We trace this saturation to whitening-type regularizers on a low-dimensional state (\cref{sec:saturation}): most latent directions change fast, and they dominate $L_2$.

The second problem is the predictor: it is inaccurate on the plans that the search selects.
These plans contain action sequences that are absent from the training trajectories, which are the sequences that planning must evaluate in order to improve on imitation.
The predictor underestimates their cost: the median true cost of the selected plans is 3.5 times the predicted cost.
Even with a non-saturating cost and a search initialized from the imitation policy, the planner solves 60.6\% of the official PushT episodes with the learned predictor and 94.4\% with the simulator in its place.

To address these two problems, we propose Planning from Imitation, a planner for JEPA world models with three components (\cref{fig:method}).
First, the search is initialized from the imitation policy, which we call the \emph{prior}, so that the planner retains what imitation already solves.
Second, plans are scored with a slow-feature distance that weights the latent directions by their slowness; it is computed in closed form from the frozen latent and restores planning toward far goals without retraining (TwoRoom: 1.7\%$\to$77.8\%; DINO-WM on official PushT goals: 36.7\%$\to$65.3\%).
Third, the predictor and the prior are retrained on the planner's own trajectories, so that the predictor becomes accurate on the plans that the search selects.
The components follow established principles: MPC around a policy prior~\cite{sikchi2021loop,hansen2024tdmpc2}, data collection on the agent's own state distribution~\cite{ross2011dagger}, and distillation of search into the policy~\cite{anthony2017exit,silver2018alphazero}; our analysis explains why a JEPA world-model planner requires each of them.
The planner keeps the frozen encoder and a single predictor, so its planning cost equals that of \lewm.

On PushT, the proposed planner solves 84.6\% of the official and 59.4\% of the cross-trajectory episodes, against 69.8\% and 8.2\% for imitation trained on the same data, including the planner's own trajectories.
It outperforms imitation in every PushT setting and is the best planner in every PushT and Cube setting.
On Cube, where the data cover the goals densely, imitation remains stronger in three of the five settings.

In summary, our contributions are as follows.
\begin{itemize}
  \item We show that the standard protocol for JEPA world models favors imitation, and we propose an evaluation with five start--goal settings and imitation trained on the same data.
  \item We explain why latent $L_2$ distance saturates under whitening-type regularizers, and we derive a closed-form slow-feature distance that recovers far goals without retraining, for \lewm and for DINO-WM.
  \item We show that the predictor limits planning from the imitation policy, and we propose Planning from Imitation, a planner that trains its single predictor on its own trajectories. On PushT, it is significantly better than every other planner, including TD-JEPA~\cite{bai2026tdjepa}, in four of five settings.
\end{itemize}

\section{Related work}%
\label{sec:related}

\textbf{Latent world models and planning.}
Planning on learned latent dynamics goes back to World Models~\cite{ha2018worldmodels} and PlaNet~\cite{hafner2019planet}, which searches actions with CEM~\cite{deboer2005cem}.
Dreamer~\cite{hafner2025dreamerv3} and TD-MPC2~\cite{hansen2024tdmpc2} learn latent dynamics together with reward and value.
JEPA models~\cite{lecun2022path,assran2023ijepa} predict in representation space without reconstruction.
DINO-WM~\cite{zhou2025dinowm} plans on frozen DINOv2 features; PLDM~\cite{sobal2025pldm} plans with JEPA-style dynamics and MPPI~\cite{williams2017mppi}; V-JEPA~2-AC~\cite{assran2025vjepa2} plans with CEM on an $L_1$ latent energy; LeWM~\cite{maes2026lewm} trains encoder and predictor end to end with SIGReg~\cite{balestriero2025lejepa}.
A study of JEPA world-model design finds CEM with $L_2$ the best of the planners and costs it compares~\cite{terver2025jepawm}.
All of them use the distance to the goal embedding as the planning cost.

\textbf{Analyses and cost fixes for LeWM.}
An independent reproduction shows that TwoRoom results depend strongly on the protocol~\cite{singh2026evaluation}.
Hierarchical planning helps only with constrained search, and CEM exploits the terminal latent cost~\cite{caselli2026mindgap}.
Anchored planning aims CEM at observed states that lead toward a far goal~\cite{liu2026aimshort}; we keep the goal and change the distance.
Several works add a training-time objective so that latent distance tracks planning progress: a step-regression head (TD-JEPA~\cite{bai2026tdjepa}), reachability auxiliaries~\cite{li2026rcaux}, trajectory reachability metrics~\cite{li2026reachability}, path costs~\cite{huang2026trajlewm}, value-shaped distances~\cite{destrade2025value}, calibration with simulator states~\cite{hu2026scale}, or decision relations between futures~\cite{liu2026djepa}; our cost instead reweights the frozen latent in closed form, with no training (\cref{sec:sfa}).
Others replace or question SIGReg~\cite{boylan2026nogaussian,le2026urjepa} or change the model or planner~\cite{zhang2026hwm,du2026vlwm,masip2026ffjepa,nguyen2026latentgeometry}.
INTACT~\cite{sun2026intact} notes that many Cube episodes start solved (results on the others: supplementary).

\textbf{Temporal distances and slow features.}
TCN~\cite{sermanet2018tcn}, VIP~\cite{ma2023vip}, dynamical distances~\cite{hartikainen2020ddl}, quasimetric RL~\cite{wang2023qrl}, and HILP~\cite{park2024hilp} train new representations whose distances follow time.
Our cost comes from slow feature analysis~\cite{wiskott2002sfa}, which is equivalent to Laplacian eigenmaps~\cite{sprekeler2011sfa}.
The Laplacian representation in RL~\cite{wu2019laplacian} and its $1/\sqrt{\lambda}$-scaled form~\cite{wang2023ralaprep} correspond to our $\beta=1$; diffusion distances~\cite{coifman2006diffusion} use exponential weights; commute distances degenerate on large graphs~\cite{vonluxburg2014hitting}.
Unlike these, we train no new network, and we use Weyl's law~\cite{ivrii2016weyl} to explain when reweighting is needed.
Dimensional collapse~\cite{jing2022dimensional,bardes2022vicreg} is the opposite problem: too few directions, not distance spread over too many.

\textbf{Planning versus imitation.}
In offline RL, methods that improve on the data outperform behavior cloning when the data are suboptimal~\cite{kumar2022prefer}, and a main bottleneck is the policy on test-time states outside the data~\cite{park2024bottleneck}.
PLDM~\cite{sobal2025pldm} finds that planning with a JEPA latent model generalizes to new layouts and suboptimal data better than model-free goal-conditioned RL.
We ask the same question inside the standard JEPA world-model protocol, against imitation trained on the same data.

\textbf{Priors, model error, and evaluation.}
Learned policies initialize or regularize MPC sampling in LOOP~\cite{sikchi2021loop} and TD-MPC2~\cite{hansen2024tdmpc2}; goal-conditioned imitation~\cite{ghosh2021gcsl} is strong on offline goal-reaching benchmarks~\cite{park2025ogbench}.
Concurrent LeWAM~\cite{fu2026lewam} trains an action model jointly with JEPA dynamics.
DAgger~\cite{ross2011dagger} aggregates data on the induced state distribution; PETS~\cite{chua2018pets}, ME-TRPO~\cite{kurutach2018metrpo}, and MBPO~\cite{janner2019mbpo} limit model bias with ensembles or short rollouts.

\section{Analysis}%
\label{sec:analysis}

We compare imitation with planning and change one factor at a time.
\Cref{sec:protocol} changes the start and the goal, \cref{sec:saturation} the cost, and \cref{sec:predictor} the predictor.

\subsection{Preliminaries and setup}
\label{sec:setup}

\begin{figure*}[t]
  \centering
  \includegraphics[width=\textwidth]{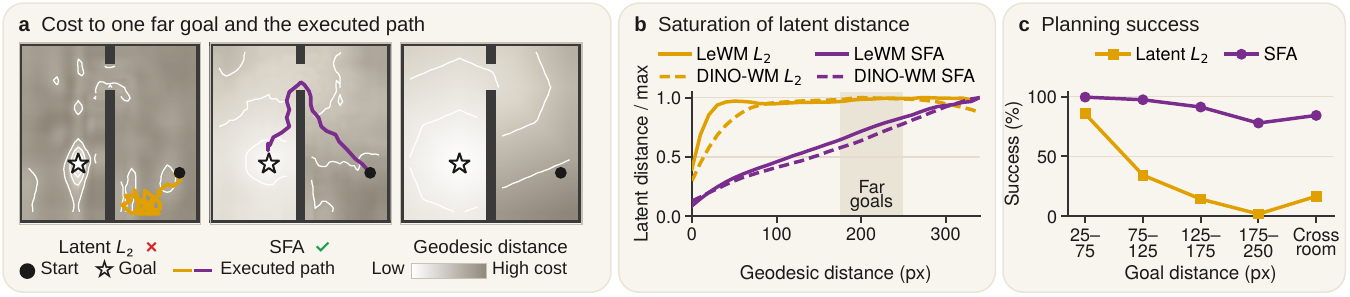}%
  \caption{\textbf{Latent $L_2$ saturates; the slow-feature cost does not} (TwoRoom; \sfa: \cref{sec:sfa}).
  (a)~Cost to one far goal at every agent position (white lines: every 20\% of the range of each map) and the path that CEM executes with it (official predictor).
  Latent $L_2$ changes only near the goal, and the agent stays in the start room; \sfa follows the geodesic distance.
  (b)~Latent against geodesic distance, each curve scaled to its maximum.
  (c)~Planning success by goal distance (600 start--goal pairs per point; the budget grows with the distance).}
  \label{fig:saturation}
\end{figure*}

\textbf{Model and planner.}
LeWM~\cite{maes2026lewm} has an encoder $E$ that maps a frame to a 192-dimensional latent $z$, and a predictor $P$ that maps a short latent history and an action block to the next latent.
Its regularizer SIGReg~\cite{balestriero2025lejepa} pushes the latent distribution toward an isotropic Gaussian.
We use the official checkpoints and the stable-worldmodel environments~\cite{maes2026stableworldmodel}, keep $E$ frozen, and keep the official planner settings.
CEM samples 300 action sequences, keeps the best 30, and iterates 30 times over a horizon of $H=5$ action blocks of 5 steps.
All 25 steps are executed before replanning.
The official cost is $\|P(z_0, a_{1:H}) - E(o_g)\|_2^2$, the squared distance between the predicted final latent and the goal embedding.

\textbf{Imitation.}
The imitation policy of \cref{sec:prior} is a goal-conditioned policy on the frozen embeddings, trained by behavior cloning~\cite{ghosh2021gcsl} on the same training trajectories.
\emph{Imitation} executes its mean action sequence without search and, like the planner, queries the policy again every 25 steps.
Some analyses already use two components of our planner.
These are \sfa, the non-saturating slow-feature cost of \cref{sec:sfa}, and CEM initialized from the imitation policy, which we then call the \emph{prior}.

\textbf{Tasks and settings.}
We use four tasks.
In TwoRoom~\cite{sobal2025pldm}, a point agent moves between two rooms, and the data use noisy actions with a weak bias toward a target.
PushT~\cite{florence2021ibc,chi2023diffusionpolicy} and Cube~\cite{park2025ogbench} have expert data, in which the agent pushes a T block or picks and places a cube.
Reacher~\cite{tassa2018dmc} is a 2-joint arm with uniform random actions.
In the official protocol of \lewm, the start is a state of a training trajectory, the goal is the state $T=25$ steps later on the same trajectory, and the budget is $2T$ steps.
We call this setting \Off, for official goals, and use $T=50$ on PushT.
\Off is exactly the distribution on which imitation is trained, so we add four settings that move the start or the goal (\cref{fig:coverage}a).
\Pthree and \Pten, for perturbed starts, first execute 3 or 10 uniform-random actions.
\Cross, for cross-trajectory goals, takes the goal from another episode.
\Far, for far goals, uses a goal $2T$ steps ahead, or $1.5T$ on PushT.

\textbf{Statistics.}
Unless noted, each cell uses 10 evaluation seeds $\times$ 50 episodes, with a standard error of about 2\,\pp.
All methods share the same starts and goals per seed, so we use paired McNemar tests~\cite{mcnemar1947} and call $p<0.05$ significant.
The supplementary material gives the budgets, 5-step re-querying, and a Holm correction per task that changes no significant comparison of Ours.

\subsection{Imitation under the standard protocol}
\label{sec:protocol}

\begin{figure}[t]
  \centering
  \includegraphics[width=\linewidth]{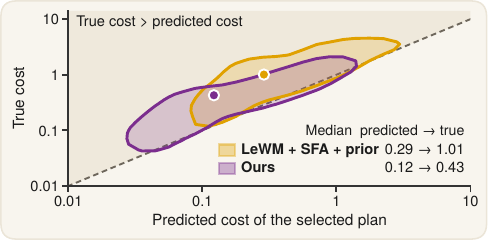}%
  \caption{\textbf{Optimizer's curse: the plans that CEM selects are worse than predicted} (official PushT goals).
  True cost: replay of the plan in the simulator.
  Regions: densest 50\% of the plans; dots: medians.
  Ours (\cref{sec:method}) lowers the true cost but stays optimistic.}
  \label{fig:audit}
\end{figure}
\begin{figure*}[t]
  \centering
  \includegraphics[width=\textwidth]{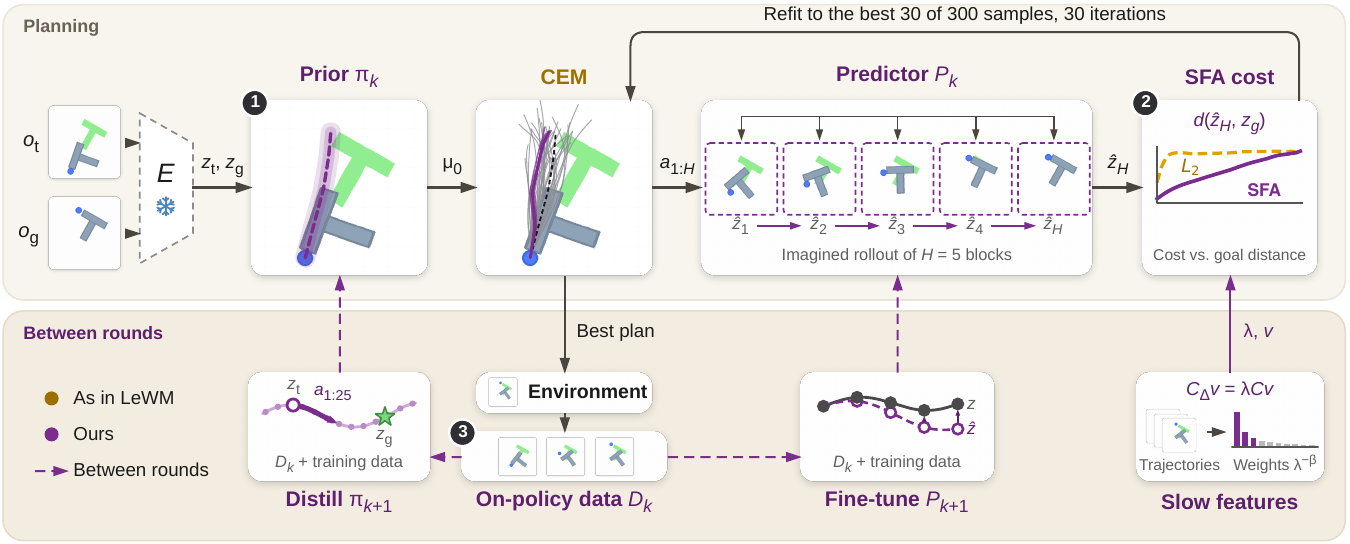}%
  \caption{\textbf{Planning from imitation.}
  Top: one replanning step on a PushT example. The prior $\pi_k$ gives the initial CEM mean (dashed), $P_k$ predicts the end embeddings of the sampled plans, and the \sfa cost (\cref{sec:sfa}) scores them.
  Bottom: between rounds, the executed segments fine-tune $P_{k+1}$ and train $\pi_{k+1}$ (on PushT from round 4; \cref{sec:onpolicy}).
  Imagined frames: nearest training frames. The plan of the prior, the samples, and the lower insets are schematic; cost inset: TwoRoom (\cref{fig:saturation}b).}
  \label{fig:method}
\end{figure*}

On official goals, imitation outperforms planning on PushT and Cube.
As \cref{tab:main} shows, it solves 70.2\% and 98.4\% of the episodes, whereas \lewm solves 42.8\% and 65.2\% with latent $L_2$ and 52.8\% and 77.0\% with \sfa.

\textbf{Off the training trajectories.}
On PushT, imitation solves 29.4\% of the \Pthree and 8.0\% of the \Cross episodes, and \lewm with latent $L_2$ stays at a similar level with 28.6\% and 12.2\%.
With \sfa, planning from the prior solves 50.4\% and 37.6\% of the same episodes.
On Reacher \Cross goals, planning with \sfa also outperforms imitation, with 62.0\% against 55.0\%.
On Cube \Cross goals, imitation stays strong at 91.2\%, which we attribute to the dense coverage of cube positions in the data.
The outcome thus depends on whether the start and goal lie on trajectories in the data, not on whether the data come from an expert.

\textbf{Distance from the training trajectories.}
We measure how far a PushT start--goal pair is from the data, as defined in the supplementary material.
A training trajectory must pass near the start and later near the goal, and the distance is the smallest sum of the two state distances, in pixels.
Imitation falls from 64.5\% on pairs that lie on a training trajectory to 5.5\% on pairs more than 80 pixels away (\cref{fig:coverage}b, left).
Off the trajectories but within 20 pixels, \lewm planning with \sfa and no prior matches imitation.
Beyond 20 pixels, planning is better, with 35.2\% against 25.2\% at \mbox{20--40} pixels ($p=0.002$).
Inside the official setting, the distance of a pair to the other training trajectories shows the same pattern (\cref{fig:coverage}b, right).
The isolated pairs are not harder for planning, and only imitation fails on them.
This suggests that a planner should keep imitation where the data cover the pair and search where they do not (\cref{sec:prior}).

\subsection{Saturation of latent distance}
\label{sec:saturation}

On far goals, the latent $L_2$ cost fails although the latent encodes the state.
On TwoRoom we place the agent on a 4-pixel grid and compare latent and geodesic distances.
Position is linearly decodable with $R^2=0.992$, consistent with~\cite{singh2026evaluation}.
Yet the latent $L_2$ distance reaches 50\% of its maximum at 10 pixels and 90\% at 30 pixels (\cref{fig:saturation}b).
Beyond about 30 pixels, all candidate end states have nearly the same cost, and CEM has no direction to follow (\cref{fig:saturation}a).
Planning can only refine plans that already end near the goal.
The problem is not specific to \lewm.
The frozen DINOv2 tokens of DINO-WM~\cite{zhou2025dinowm}, which have no whitening regularizer, saturate later but still well before the far goals, with 90\% at 70 pixels.
Whitening is thus not necessary for saturation, but it makes the distance saturate earlier.

\textbf{Mechanism.}
We argue that a JEPA prediction loss with a whitening-type regularizer behaves like linear slow feature analysis~\cite{wiskott2002sfa} and yields slow features that are whitened to equal variance.
On a state manifold of intrinsic dimension $d$, slow features approximate Laplacian eigenfunctions~\cite{sprekeler2011sfa}, whose slowness grows by Weyl's law~\cite{ivrii2016weyl} as $\lambda_k \propto k^{2/d}$, so most features are fast and vary on a short length scale.
$L_2$ weights all directions equally.
A few of these length scales apart, most coordinates are decorrelated, and the distance saturates at a scale that the supplementary material derives.
The official checkpoints match this picture.
On TwoRoom, the 8 slowest directions carry only 10\% of the latent variance.
The slope of the slowness spectrum gives intrinsic dimensions $\hat d$ of 2.2 and 2.1 on TwoRoom and Reacher, where the true value is 2, and of 3.4 and 4.5 on PushT and Cube.
The argument uses only the whitening and not the form of SIGReg.
It suggests the remedy of \cref{sec:sfa}, which is to weight latent directions by their slowness.

\begin{table*}[t]
\centering
\setlength{\tabcolsep}{2.4pt}
\renewcommand{\arraystretch}{1.0}
\resizebox{\textwidth}{!}{%
\begin{tabular}{lccccc@{\hspace{6pt}}ccccc@{\hspace{6pt}}ccccc@{\hspace{6pt}}ccccc}
\toprule
 & \multicolumn{5}{c}{PushT} & \multicolumn{5}{c}{Cube} & \multicolumn{5}{c}{Reacher} & \multicolumn{5}{c}{TwoRoom} \\
\cmidrule(lr){2-6}\cmidrule(lr){7-11}\cmidrule(lr){12-16}\cmidrule(lr){17-21}
\rlap{Method}\phantom{Upper bound: oracle predictor + distilled prior} & Off. & P3 & P10 & Cross & Far & Off. & P3 & P10 & Cross & Far & Off. & P3 & P10 & Cross & Far & Off. & P3 & P10 & Cross & Far \\
\midrule
\multicolumn{21}{l}{\textbf{Cost functions in LeWM}} \\
\quad Latent $L_2$~\cite{maes2026lewm} & 42.8 & 28.6 & 27.2 & 12.2 & 20.2 & 65.2 & 54.8 & 48.2 & 16.4 & 51.2 & 81.6 & 82.2 & \underline{83.6} & 25.4 & 95.0 & 87.6 & 86.0 & 84.0 & 71.2 & 55.6 \\
\quad Learned temporal distance & 29.8 & 19.2 & 16.4 & 6.4 & 17.0 & 51.0 & 46.2 & 45.4 & 6.0 & 39.4 & 40.0 & 35.8 & 38.0 & 13.8 & 58.8 & 89.8 & 91.4 & 93.4 & 90.0 & 91.6 \\
\quad Data-graph geodesic & 47.6 & 32.6 & 31.2 & 18.2 & 31.0 & 78.2 & 59.0 & 48.0 & 54.0 & 61.2 & 80.4 & 82.8 & 80.8 & \textbf{64.8} & 99.0 & \underline{99.8} & \textbf{100.0} & \underline{99.8} & 98.0 & \underline{99.8} \\
\quad TD-JEPA cost head~\cite{bai2026tdjepa} & 54.0 & 42.6 & 35.8 & 22.0 & 36.4 & 74.0 & 56.6 & 48.6 & 38.2 & 54.6 & 84.4 & 84.0 & 83.0 & 49.4 & 97.6 & \textbf{100.0} & \textbf{100.0} & \textbf{100.0} & 93.8 & 96.0 \\
\quad Our slow-feature cost SFA & 52.8 & 36.2 & 32.6 & 20.6 & 30.6 & 77.0 & 59.2 & 48.8 & 56.4 & 64.0 & 81.2 & 81.0 & 80.6 & 62.0 & 97.4 & 96.4 & 97.0 & 97.2 & 96.2 & 97.4 \\
\midrule
\multicolumn{21}{l}{\textbf{Offline planners}} \\
\quad LeWM + SFA + prior & 60.6 & 50.4 & 43.4 & 37.6 & 48.8 & 89.2 & 67.0 & \underline{54.4} & 67.0 & 68.8 & 83.6 & 84.2 & 81.0 & 64.0 & 97.6 & 97.2 & \underline{98.0} & 98.0 & \underline{99.0} & 99.2 \\
\quad LeWM + SFA + prior \\[-1.5pt]
\quad\quad + pessimistic ensemble & \underline{80.0} & \underline{60.6} & \underline{57.2} & \underline{47.6} & \underline{64.4} & \underline{90.4} & \underline{68.8} & \underline{54.4} & \underline{68.4} & \underline{72.4} & \textbf{88.6} & \textbf{86.2} & \textbf{85.0} & 64.2 & 99.0 & \textbf{100.0} & \textbf{100.0} & \textbf{100.0} & 97.6 & 99.4 \\
\quad DINO-WM~\cite{zhou2025dinowm,oberweger2026pointcloud} & 36.7 & 25.3 & 22.0 & 15.3 & 20.7 & 70.0 & 56.0 & 48.0 & 33.3 & 43.3 & 79.3 & 78.0 & 74.7 & 46.7 & \textbf{99.3} & \textbf{100.0} & \textbf{100.0} & \textbf{100.0} & 82.7 & 95.3 \\
\quad DINO-WM + SFA & 65.3 & 50.7 & 44.7 & 25.3 & 44.7 & 77.3 & 60.0 & 49.3 & 46.7 & 54.0 & 80.0 & 81.3 & 74.7 & 52.0 & 98.7 & \textbf{100.0} & \textbf{100.0} & \textbf{100.0} & 92.0 & 98.0 \\
\midrule
\textbf{Ours} & \textbf{84.6} & \textbf{70.8} & \textbf{61.6} & \textbf{59.4} & \textbf{74.2} & \textbf{94.6} & \textbf{69.4} & \textbf{57.0} & \textbf{69.8} & \textbf{76.8} & \underline{87.0} & \underline{85.2} & 83.2 & \underline{64.6} & \underline{99.2} & \textbf{100.0} & \textbf{100.0} & \textbf{100.0} & \textbf{100.0} & \textbf{100.0} \\
\midrule
\noalign{\vskip-\belowrulesep{\color{black!10}\hrule height\dimexpr 4\dimexpr\arraystretch\normalbaselineskip\relax+\belowrulesep+\aboverulesep\relax}\vskip-\dimexpr 4\dimexpr\arraystretch\normalbaselineskip\relax+\belowrulesep+\aboverulesep\relax\vskip\belowrulesep}
\multicolumn{21}{l}{\textbf{References}} \\
\quad Imitation & 70.2 & 29.4 & 22.4 & 8.0 & 58.8 & 98.4 & 68.2 & 52.6 & 91.2 & 94.0 & 78.0 & 75.4 & 74.6 & 55.0 & 89.8 & 100.0 & 100.0 & 99.8 & 99.6 & 99.8 \\
\quad Imitation with the data of Ours & 69.8 & 30.2 & 20.8 & 8.2 & 54.8 & 98.4 & 70.0 & 52.2 & 87.8 & 93.8 & 78.6 & 75.6 & 74.2 & 57.4 & 87.6 & 99.4 & 99.4 & 99.2 & 95.0 & 97.6 \\
\quad Oracle predictor + distilled prior & 95.2 & 91.6 & 85.6 & 64.0 & 86.8 & 99.6 & 79.6 & 64.4 & 88.8 & 91.2 & 100.0 & 100.0 & 100.0 & 67.6 & 100.0 & 100.0 & 100.0 & 100.0 & 100.0 & 100.0 \\
\bottomrule
\end{tabular}}
\caption{\textbf{Main results}: success (\%); settings: \cref{fig:coverage}a. Bold / underlined: best / second-best planner; only Ours uses on-policy data. Shaded rows are not ranked: a planner is justified only if it exceeds imitation, which uses no search; the oracle is the simulator, an upper bound. On Cube, about a third of the Off., P3, and P10 episodes start solved~\cite{sun2026intact}.}
\label{tab:main}
\end{table*}

\subsection{Predictor error under planning}
\label{sec:predictor}

To measure how much the predictor limits planning, we replace it by the simulator, called the oracle predictor.
Each CEM candidate is executed from the true state in a copy of the environment, the final frame is rendered and encoded by $E$, and the same cost is applied.
With the oracle predictor, planning from the prior solves 94.4\% of the official PushT episodes, against 60.6\% with the official predictor ($p<10^{-40}$).
With the distilled prior of \cref{sec:distill}, it solves 95.2\% (\cref{tab:main}).
\Cref{fig:audit} audits the 1350 plans that CEM selects.
Their median predicted cost is 0.29, but their median true cost is 1.01, which is 3.5 times higher.
This is the optimizer's curse~\cite{smith2006optimizer}, in which selecting the best of many noisy estimates favors the optimistic ones.
The selected plans contain action sequences that the training trajectories do not, and planning must evaluate such sequences to improve on imitation.
This implies that the predictor needs data on the plans that the planner selects (\cref{sec:onpolicy}).

\section{Planning from Imitation}
\label{sec:method}

The analysis of \cref{sec:protocol,sec:saturation,sec:predictor} leaves three requirements for a planner.
It should keep what imitation solves near the training trajectories, its cost should rank states that are far from the goal, and its predictor should be accurate on the plans that the search selects.
Planning from Imitation meets each requirement with one component, as \cref{fig:method} shows.
In \cref{sec:prior}, CEM starts from an imitation prior.
In \cref{sec:sfa}, a slow-feature cost scores the plans.
In \cref{sec:onpolicy}, the planner's own trajectories refine the predictor and the prior.
The encoder $E$ stays frozen, the CEM settings are those of \cref{sec:setup}, and planning uses one predictor.
The method is a form of policy improvement with search~\cite{anthony2017exit,silver2018alphazero,sikchi2021loop,hansen2024tdmpc2} on the frozen latent of a JEPA world model, with pseudo-code in the supplementary material.

\subsection{Search from the imitation prior}
\label{sec:prior}

The prior $\pi_\theta(a_{1:L}\mid z_t,z_g)$ is a goal-conditioned policy over the next $L=25$ actions, the $H=5$ action blocks of one plan.
A small MLP on the frozen embeddings $z_t=E(o_t)$ of the current frame and $z_g=E(o_g)$ of the goal frame outputs the mean $\mu_\theta$ and the standard deviation of a diagonal Gaussian.
We train it by behavior cloning with hindsight goals~\cite{ghosh2021gcsl}.
For a state at step $t$ of a training trajectory, the goal is the state $j$ steps later on the same trajectory, and the loss is the negative log-likelihood of the next $L$ actions $a_{t:t+L-1}$,
\begin{equation}
  \mathcal{L}_{\pi}(\theta) = -\,\mathbb{E}_{t,\,j}\,\log \pi_\theta\big(a_{t:t+L-1}\mid z_t, z_{t+j}\big),
  \label{eq:bc}
\end{equation}
with $j$ uniform up to 75 steps on PushT and 50 elsewhere.
At every replanning step, the planner sets the initial CEM mean to the prior mean, $\mu_0=\mu_\theta(z_t,z_g)$, and keeps the default initial variance.
The search then runs as in \lewm, and \cref{sec:exp_ablation} tests variants.
The prior thus decides only where the search starts.
Under the cost, CEM can move away from the plan that imitation would execute.

\subsection{Slow-feature cost}
\label{sec:sfa}

The cost should tell the search how far a predicted state is from the goal, also when the two are far apart.
As \cref{sec:saturation} argues, only the slow directions of a whitened latent carry this information, so we estimate them and give them more weight.
On 20k frames of unlabeled training trajectories we solve the generalized eigenproblem
\begin{equation}
  C_\Delta v_i = \lambda_i C v_i, \qquad v_i^\top C v_j=\delta_{ij},
  \label{eq:sfa}
\end{equation}
where $C$ is the latent covariance and $C_\Delta$ the covariance of latent differences across one action block.
A small $\lambda_i$ marks a slow direction $v_i$, one that changes little per action block.
The slow-feature cost weights each direction by its slowness,
\begin{equation}
  d_\beta^2(z,g) = \sum_i \lambda_i^{-\beta}\big(v_i^\top (z-g)\big)^2 ,
  \label{eq:cost}
\end{equation}
and the planner minimizes $d_\beta^2\big(P(z_0,a_{1:H}),\,E(o_g)\big)$ over the plan $a_{1:H}$.
$\beta=0$ is the whitened distance, and larger $\beta$ puts more weight on slow directions.
The cost is still a quadratic form, so CEM uses it unchanged.
It needs no graph, labels, or retraining, and it costs one matrix product per candidate.
By Weyl's law, $d_\beta$ grows as $r^{\beta-d/2}$ with the distance $r$ between states for $d/2<\beta<1+d/2$, and for larger $\beta$ only the slowest directions count.
The boundary $\beta^\ast \approx 1 + d/2$ gives $\beta=2$ for $d=2$.
We fixed $\beta=2$ for all tasks on a TwoRoom probe of latent against geodesic distances, without evaluation episodes, and call $d_2$ the \sfa cost.
The supplementary material gives the derivation and $\beta$ scans that confirm this choice.

\subsection{On-policy refinement}
\label{sec:onpolicy}

\begin{figure*}[t]
  \centering
  \includegraphics[width=\textwidth]{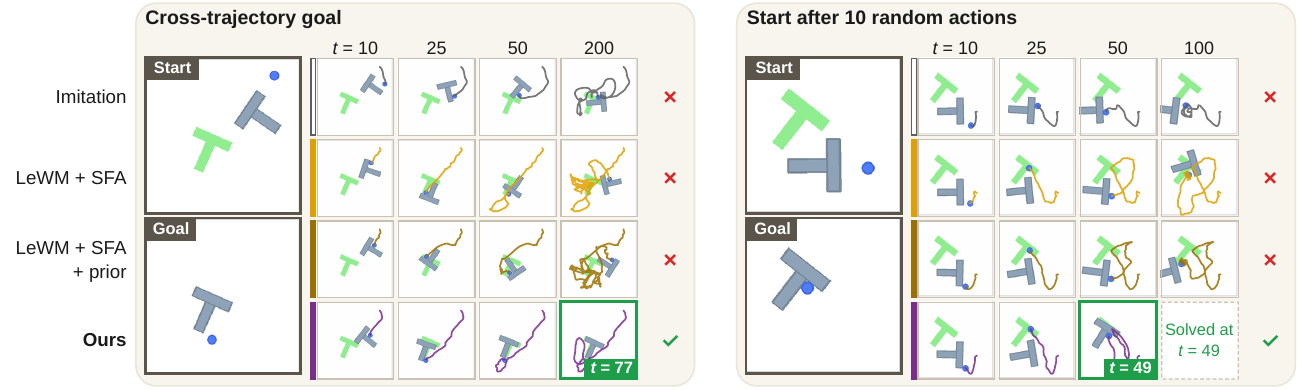}
  \caption{\textbf{PushT episodes that only Ours solves.}
  Green T: goal pose of the block; line: agent path (blue disk) up to step $t$; last column: end of the budget; green frame: the step that solves the episode.
  Frames: rerun with the outcomes of \cref{tab:main} (supplementary).}
  \label{fig:rollouts}
\end{figure*}

The training trajectories cannot supply the plans on which the predictor fails, because the search itself produces them.
The planner therefore alternates between acting and training on what it executed (\cref{fig:method}).

\textbf{On-policy predictor data.}
Starting from the official predictor $P_0$ and the prior $\pi_0$ of \cref{sec:prior}, round $k{+}1$ runs the current planner with $P_k$, $\pi_k$, and the \sfa cost on seeds that are disjoint from the evaluation seeds.
At every replanning step the planner executes the selected plan, encodes the frame after each action block, and stores the segment $(z_0,a_{1:H},z_{1:H})$.
We write $\mathcal{D}_k$ for all segments stored so far.
The reported runs also store simulator replays of 8 further candidates per step, which the PushT rerun of \cref{sec:exp_ablation} shows to be unnecessary.
$P_{k+1}$ is then fine-tuned from $P_0$ with the prediction loss of \lewm, the squared error between the predicted next latent and the encoding of the next frame by the frozen $E$.
Every batch takes 75\% of its clips from the training trajectories and 25\% from $\mathcal{D}_k$.

\textbf{Distilled prior.}\label{sec:distill}
We also retrain the prior with \cref{eq:bc} on equal parts training trajectories and executed planner trajectories, with hindsight goals up to 200 steps on PushT and 100 elsewhere.
On PushT, rounds 1--3 keep $\pi_0$ and the prior is retrained from round 4 on.
On the other tasks it is retrained in every round.
The distilled prior moves the CEM initialization toward plans that the planner found successful, including starts and goals off the training trajectories.

\textbf{Final planner.}\label{sec:final}
\emph{Ours} is $P_K$ with $\pi_K$ and the \sfa cost, with $K=9$ rounds on PushT and $K=3$ on the other tasks.
A replanning step costs the same as with \lewm (\cref{sec:exp_components}).

\section{Experiments}
\label{sec:exp}

\textbf{Baselines.}
All baselines use the official encoder, CEM settings, and episodes of \cref{sec:setup}.
The \emph{cost baselines} keep the official predictor and use latent $L_2$, a learned temporal distance, a geodesic on a 10-nearest-neighbor graph of 20k training latents with temporal edges, our \sfa, and the TD-JEPA quasimetric head~\cite{bai2026tdjepa}, run with the authors' code on the frozen latents as a terminal cost.
The supplementary material adds its running cost on Reacher.
The \emph{planner with a prior} is \lewm with the \sfa cost and the prior as CEM initialization.
\emph{Imitation} without search is the prior or a prior trained on the same data as Ours (\cref{sec:exp_main}).
The \emph{model-error baseline} replaces on-policy data with a pessimistic ensemble of the official predictor and three predictors trained on the training trajectories, with cost \mbox{$\mathrm{mean}+\beta_{\mathrm{dis}}\cdot\mathrm{std}$} as in PLDM~\cite{sobal2025pldm}.
We tune $\beta_{\mathrm{dis}}$ per task on evaluation seeds \mbox{1--3}.
We also test third-party DINO-WM checkpoints trained on the \lewm data~\cite{oberweger2026pointcloud} on seeds \mbox{1--3}.
The oracle predictor uses seeds 1--5 on Cube and Reacher.%

\subsection{Main results}
\label{sec:exp_main}

\textbf{Imitation with the same data.}
Ours uses on-policy trajectories that the offline baselines do not see.
To separate planning from the extra data, we train imitation on the same data with the recipe of the prior (\cref{tab:main}).
This imitation is no better than the prior, and Ours is significantly better than it in 13 of 20 cells, among them every PushT and Reacher setting.
On PushT, Ours solves 84.6\% against 69.8\% on \Off and 59.4\% against 8.2\% on \Cross.
The on-policy data thus improve the planner but not imitation.
As with the prior, imitation stays significantly better on Cube official, cross-trajectory, and far goals.

\textbf{Costs.}
On TwoRoom, the \sfa cost follows the geodesic distance, and success stays high up to the far goals (\cref{fig:saturation}).
On the 175--250 pixel band, latent $L_2$ solves 1.7\% and \sfa 77.8\%.
A learned temporal distance, an MLP that regresses the step gap similar to~\cite{hartikainen2020ddl}, solves 46.0\%.
With the official predictor and no prior (\cref{tab:main}, first block), \sfa is significantly better than $L_2$ in 15 of the 20 cells, with the largest gains on cross-trajectory and far goals, and never significantly worse.
The data-graph cost is close to \sfa on PushT, Cube, and Reacher, but needs the 20k stored latents and graph searches at planning time, while \sfa is one quadratic form.
The learned temporal distance is significantly worse than \sfa in all 20 cells.
The TD-JEPA head is not better than \sfa overall.
It is significantly better in 5 cells and worse in 4, among them the cross-trajectory goals of Cube, Reacher, and TwoRoom, with 38.2\% against 56.4\% on Cube, where its distance has no supervision across episodes.
On DINO-WM, \sfa improves every PushT setting, from 36.7\% to 65.3\% on \Off, and is never significantly worse.
DINO-WM with \sfa stays below Ours.

\textbf{PushT.} Ours is above every baseline, imitation included, in all five settings, and significantly above the best baseline of each column in four (\cref{tab:main}).
With the official 25-step goals, where latent $L_2$, \sfa, and imitation all reach 81--83\%, Ours solves 97.2\%.
\Cref{fig:rollouts} shows two episodes that only Ours solves.
With one predictor instead of four, Ours gains 4.4--11.8 points over the pessimistic ensemble, the strongest baseline, and 9.8--11.8 points on \Pthree, \Cross, and \Far, so pessimism does not replace on-policy data.
The supplementary material details the 25-step goals and the DINO-WM runs.

\textbf{Cube.} Ours is the best planner in all five settings, significantly so on official and far goals. Imitation is better on official, cross-trajectory, and far goals (\cref{sec:protocol}), and Ours is better under 10-step perturbed starts, with 57.0\% against 52.6\% ($p=0.003$).
The oracle predictor stays above Ours in all five settings, so the predictor still limits planning.

\textbf{Reacher and TwoRoom.} On Reacher, no planner is significantly better than Ours, and latent $L_2$ and \sfa differ only on cross-trajectory goals, with 25.4\% against 62.0\%.
On these goals even the oracle predictor brings no gain, with 67.6\% against 66.8\% for Ours on the same 5 seeds, so the remaining failures are not caused by the predictor.
On TwoRoom, latent $L_2$ drops to 55.6\% on far goals, while the planners with a prior or on-policy data are near 100\%.

\subsection{Ablation study}
\label{sec:exp_components}

\begin{table}[t]
\centering
\setlength{\tabcolsep}{4pt}
\small
\begin{tabular}{lccc}
\toprule
PushT & Off. & P3 & Cross \\
\midrule
LeWM, latent $L_2$ & 42.8 & 28.6 & 12.2 \\
\quad + slow-feature cost & 52.8\rlap{$^\ast$} & 36.2\rlap{$^\ast$} & 20.6\rlap{$^\ast$} \\
\quad + prior as CEM init.\ (round 0) & 60.6\rlap{$^\ast$} & 50.4\rlap{$^\ast$} & 37.6\rlap{$^\ast$} \\
\quad + on-policy data, 1 round & 77.6\rlap{$^\ast$} & 62.0\rlap{$^\ast$} & 46.2\rlap{$^\ast$} \\
\quad + on-policy data, 3 rounds & 79.6 & 66.0 & 52.2\rlap{$^\ast$} \\
\quad + distilled prior (round 4) & 81.4 & 69.0 & 58.0\rlap{$^\ast$} \\
\quad + 9 rounds = \textbf{Ours} & 84.6 & 70.8 & 59.4 \\
\midrule
Imitation: prior & 70.2 & 29.4 & 8.0 \\
Imitation: distilled prior (round 9) & 67.6 & 25.6 & 6.6 \\
\bottomrule
\end{tabular}
\caption{\textbf{Ablation on PushT} (success, \%; 500 episodes per cell). Each row adds one component; $^\ast$significant against the row above (paired McNemar, $p<0.05$). Last two rows: no search.}
\label{tab:components}
\end{table}

\Cref{tab:components} adds one component at a time on PushT.
The prior as CEM initialization adds 7.8--17.0 points over \sfa, and the first on-policy round adds another 8.6--17.0 points, significant in all three settings.
The distilled prior adds 5.8 points on cross-trajectory goals, from 52.2\% to 58.0\% ($p=0.028$).
Rounds 5 to 9 together add at most 3.2 points, which is not significant ($p\ge0.093$).

\textbf{Rounds and cost.}
The exact number of rounds matters little.
On PushT, any stopping round from 4 to 10 changes \Off success by at most 3.2 points.
The 9 PushT rounds use 0.91M environment steps, against 2.3M frames of training data, and 1.9\,h of training on one RTX 6000D.

\textbf{Design choices.}\label{sec:exp_ablation}
We ablate Ours on PushT \Off and \Pthree.
With the prior $\pi_0$ of \cref{sec:prior} in place of the distilled prior, success is 83.8\% and 67.6\%, not significantly below the 84.6\% and 70.8\% of Ours.
A strong penalty on the distance to the prior with $\lambda=0.3$ lowers \Pthree success to 64.8\% ($p=0.008$).
Five other changes move success by at most 2.8 points: a weaker penalty, the prior variance as the initial CEM variance, 10 CEM iterations, 600 samples, and mixing $L_2$ into the cost.
The reported runs also replayed the 8 lowest-cost candidates of the last CEM iteration in a copy of the simulator. Rerunning all 9 PushT rounds without these replays gives an equally good planner ($p\ge0.46$ in each setting), so the method needs no resettable simulator.
On the same GPU, a replanning step takes 0.33\,s for \lewm and 0.32\,s for Ours, and the prior itself takes 2\,ms.
The supplementary material gives all rounds, costs, and ablations.

\subsection{What remains}
\label{sec:exp_remaining}

The oracle predictor is still 4.6--24.0 points above Ours on PushT (\cref{tab:main}).
The gap is smallest on cross-trajectory goals, where even the oracle predictor solves only 64.0\% and Ours 59.4\% ($p=0.058$).
On-policy data do not remove the optimism of the predictor, but they make the selected plans much better.
The median true cost falls from 1.01 to 0.43, against a predicted 0.12 (\cref{fig:audit}).
On cross-trajectory goals, the search and the budget limit planning more than the predictor does.
Doubling the budget from 200 to 400 steps raises Ours from 59.4\% to 66.6\% ($p=1.4{\times}10^{-5}$).

\section{Limitations and conclusion}%
\label{sec:conclusion}

\textbf{Limitations.}
We study the full method on one model family (\lewm) with a frozen encoder; on DINO-WM we test only the \sfa cost, with 3 seeds.
The on-policy rounds use environment interaction that the offline baselines do not use (0.9M steps on PushT, \cref{sec:exp_components}).
The perturbed and cross-trajectory settings are our design, and other distribution shifts may behave differently.
Imitation uses a Gaussian MLP prior; a multimodal policy such as a diffusion policy~\cite{chi2023diffusionpolicy} may narrow the gap, and the planner can start from any such prior.
The rule $\beta^\ast\approx1+d/2$ holds on TwoRoom but overestimates the best $\beta$ on PushT, and the number of rounds was set with a pilot run on evaluation seeds, although the exact number matters little (\cref{sec:exp_components}).

\textbf{Conclusion.}
Planning with a JEPA world model is justified where the planner outperforms imitation of the same data.
In the standard protocol it often does not, because start and goal lie on one training trajectory.
Off the training trajectories, latent $L_2$ saturates and the predictor is least accurate on the selected plans.
A planner that starts from imitation, uses the slow-feature distance, and trains its predictor on its own trajectories addresses both at the planning cost of \lewm; it outperforms imitation in every PushT setting, but not on the Cube goals that the data cover.
We recommend that evaluations of latent planners include goals from other trajectories, imitation trained on the same data, and an oracle predictor in place of the learned one.

\section*{LLM Usage Statement}
We used Claude (Anthropic), a large language model assistant, during this project.
It wrote and ran experiment orchestration scripts and analysis code under the authors' direction, computed the statistics, generated the plots from our result files, and drafted and edited parts of the text.
We also used Gemini (Google), another large language model, to polish the wording of the text.
The authors designed the study, checked the code, verified every reported number against the raw result files, and revised and approved the final text.
No LLM output is reported as experimental data. The authors take full responsibility for the content.

{
    \small
    \bibliographystyle{ieeenat_fullname}
    \bibliography{refs}

\begin{thebibliography}{64}
\providecommand{\natexlab}[1]{#1}
\providecommand{\url}[1]{\texttt{#1}}
\expandafter\ifx\csname urlstyle\endcsname\relax
  \providecommand{\doi}[1]{doi: #1}\else
  \providecommand{\doi}{doi: \begingroup \urlstyle{rm}\Url}\fi

\bibitem[Anthony et~al.(2017)Anthony, Tian, and Barber]{anthony2017exit}
Thomas Anthony, Zheng Tian, and David Barber.
\newblock Thinking fast and slow with deep learning and tree search.
\newblock In \emph{NeurIPS}, 2017.

\bibitem[Assran et~al.(2023)Assran, Duval, Misra, Bojanowski, Vincent, Rabbat,
  LeCun, and Ballas]{assran2023ijepa}
Mahmoud Assran, Quentin Duval, Ishan Misra, Piotr Bojanowski, Pascal Vincent,
  Michael Rabbat, Yann LeCun, and Nicolas Ballas.
\newblock Self-supervised learning from images with a joint-embedding
  predictive architecture.
\newblock In \emph{CVPR}, 2023.

\bibitem[Assran et~al.(2025)Assran, Bardes, Fan, Garrido, Howes, Komeili,
  Muckley, Rizvi, Roberts, Sinha, Zholus, Arnaud, Gejji, Martin, Hogan, Dugas,
  Bojanowski, Khalidov, Labatut, Massa, Szafraniec, Krishnakumar, Li, Ma,
  Chandar, Meier, LeCun, Rabbat, and Ballas]{assran2025vjepa2}
Mido Assran, Adrien Bardes, David Fan, Quentin Garrido, Russell Howes, Mojtaba
  Komeili, Matthew Muckley, Ammar Rizvi, Claire Roberts, Koustuv Sinha, Artem
  Zholus, Sergio Arnaud, Abha Gejji, Ada Martin, Francois~Robert Hogan, Daniel
  Dugas, Piotr Bojanowski, Vasil Khalidov, Patrick Labatut, Francisco Massa,
  Marc Szafraniec, Kapil Krishnakumar, Yong Li, Xiaodong Ma, Sarath Chandar,
  Franziska Meier, Yann LeCun, Michael Rabbat, and Nicolas Ballas.
\newblock {V-JEPA} 2: Self-supervised video models enable understanding,
  prediction and planning.
\newblock \emph{arXiv preprint arXiv:2506.09985}, 2025.

\bibitem[Bai and Xiong(2026)]{bai2026tdjepa}
Jiaxin Bai and Jiaxuan Xiong.
\newblock Progress-{JEPA}: Plan-aware representation learning for latent world
  model predictive control.
\newblock \emph{arXiv preprint arXiv:2607.25337}, 2026.
\newblock Titled ``Temporal-Distance {JEPA}'' (TD-JEPA) in earlier versions.

\bibitem[Balestriero and LeCun(2025)]{balestriero2025lejepa}
Randall Balestriero and Yann LeCun.
\newblock {LeJEPA}: Provable and scalable self-supervised learning without the
  heuristics.
\newblock \emph{arXiv preprint arXiv:2511.08544}, 2025.

\bibitem[Bardes et~al.(2022)Bardes, Ponce, and LeCun]{bardes2022vicreg}
Adrien Bardes, Jean Ponce, and Yann LeCun.
\newblock {VICReg}: Variance-invariance-covariance regularization for
  self-supervised learning.
\newblock In \emph{ICLR}, 2022.

\bibitem[Boylan and Hokamp(2026)]{boylan2026nogaussian}
Jack Boylan and Chris Hokamp.
\newblock No {G}aussian required: Contrastive inverse dynamics for {JEPA} world
  models.
\newblock \emph{arXiv preprint arXiv:2608.17542}, 2026.

\bibitem[Caselli et~al.(2026)Caselli, Massafra, Punzo, Lo~Sardo, Pantelidis,
  and Bhethanabhotla]{caselli2026mindgap}
Niccol{\`o} Caselli, Francesco Massafra, Samuele Punzo, Salvatore Lo~Sardo,
  Ippokratis Pantelidis, and Sathya~Kamesh Bhethanabhotla.
\newblock Mind the gap: Promises and pitfalls of hierarchical planning in
  {LeWorldModel}.
\newblock \emph{arXiv preprint arXiv:2607.12547}, 2026.

\bibitem[Chi et~al.(2023)Chi, Feng, Du, Xu, Cousineau, Burchfiel, and
  Song]{chi2023diffusionpolicy}
Cheng Chi, Siyuan Feng, Yilun Du, Zhenjia Xu, Eric Cousineau, Benjamin
  Burchfiel, and Shuran Song.
\newblock Diffusion policy: Visuomotor policy learning via action diffusion.
\newblock In \emph{RSS}, 2023.

\bibitem[Chua et~al.(2018)Chua, Calandra, McAllister, and Levine]{chua2018pets}
Kurtland Chua, Roberto Calandra, Rowan McAllister, and Sergey Levine.
\newblock Deep reinforcement learning in a handful of trials using
  probabilistic dynamics models.
\newblock In \emph{NeurIPS}, 2018.

\bibitem[Coifman and Lafon(2006)]{coifman2006diffusion}
Ronald~R. Coifman and St{\'e}phane Lafon.
\newblock Diffusion maps.
\newblock \emph{Applied and Computational Harmonic Analysis}, 21\penalty0
  (1):\penalty0 5--30, 2006.

\bibitem[de~Boer et~al.(2005)de~Boer, Kroese, Mannor, and
  Rubinstein]{deboer2005cem}
Pieter-Tjerk de Boer, Dirk~P. Kroese, Shie Mannor, and Reuven~Y. Rubinstein.
\newblock A tutorial on the cross-entropy method.
\newblock \emph{Annals of Operations Research}, 134:\penalty0 19--67, 2005.

\bibitem[Destrade et~al.(2025)Destrade, Bounou, Le~Lidec, Ponce, and
  LeCun]{destrade2025value}
Matthieu Destrade, Oumayma Bounou, Quentin Le~Lidec, Jean Ponce, and Yann
  LeCun.
\newblock Value-guided action planning with {JEPA} world models.
\newblock \emph{arXiv preprint arXiv:2601.00844}, 2025.

\bibitem[Du et~al.(2026)Du, Zhang, Wang, and Wang]{du2026vlwm}
Tianqi Du, Qi Zhang, Yifei Wang, and Yisen Wang.
\newblock Beyond the next step: Variable-length latent world models for
  long-horizon planning.
\newblock \emph{arXiv preprint arXiv:2606.21775}, 2026.

\bibitem[Florence et~al.(2021)Florence, Lynch, Zeng, Ramirez, Wahid, Downs,
  Wong, Lee, Mordatch, and Tompson]{florence2021ibc}
Pete Florence, Corey Lynch, Andy Zeng, Oscar Ramirez, Ayzaan Wahid, Laura
  Downs, Adrian Wong, Johnny Lee, Igor Mordatch, and Jonathan Tompson.
\newblock Implicit behavioral cloning.
\newblock In \emph{CoRL}, 2021.

\bibitem[Fu et~al.(2026)Fu, Siebert, Halicki, and Balestriero]{fu2026lewam}
Minghao Fu, Tavis Siebert, Eryk Halicki, and Randall Balestriero.
\newblock {LeWAM}: End-to-end world and action modeling with {JEPAs}.
\newblock \emph{arXiv preprint arXiv:2610.12818}, 2026.

\bibitem[Ghosh et~al.(2021)Ghosh, Gupta, Reddy, Fu, Devin, Eysenbach, and
  Levine]{ghosh2021gcsl}
Dibya Ghosh, Abhishek Gupta, Ashwin Reddy, Justin Fu, Coline Devin, Benjamin
  Eysenbach, and Sergey Levine.
\newblock Learning to reach goals via iterated supervised learning.
\newblock In \emph{ICLR}, 2021.

\bibitem[Ha and Schmidhuber(2018)]{ha2018worldmodels}
David Ha and J{\"u}rgen Schmidhuber.
\newblock World models.
\newblock \emph{arXiv preprint arXiv:1803.10122}, 2018.

\bibitem[Hafner et~al.(2019)Hafner, Lillicrap, Fischer, Villegas, Ha, Lee, and
  Davidson]{hafner2019planet}
Danijar Hafner, Timothy Lillicrap, Ian Fischer, Ruben Villegas, David Ha,
  Honglak Lee, and James Davidson.
\newblock Learning latent dynamics for planning from pixels.
\newblock In \emph{ICML}, 2019.

\bibitem[Hafner et~al.(2025)Hafner, Pasukonis, Ba, and
  Lillicrap]{hafner2025dreamerv3}
Danijar Hafner, Jurgis Pasukonis, Jimmy Ba, and Timothy Lillicrap.
\newblock Mastering diverse control tasks through world models.
\newblock \emph{Nature}, 640:\penalty0 647--653, 2025.

\bibitem[Hansen et~al.(2024)Hansen, Su, and Wang]{hansen2024tdmpc2}
Nicklas Hansen, Hao Su, and Xiaolong Wang.
\newblock {TD-MPC2}: Scalable, robust world models for continuous control.
\newblock In \emph{ICLR}, 2024.

\bibitem[Hartikainen et~al.(2020)Hartikainen, Geng, Haarnoja, and
  Levine]{hartikainen2020ddl}
Kristian Hartikainen, Xinyang Geng, Tuomas Haarnoja, and Sergey Levine.
\newblock Dynamical distance learning for semi-supervised and unsupervised
  skill discovery.
\newblock In \emph{ICLR}, 2020.

\bibitem[Hu et~al.(2026)Hu, Zheng, Bo, Wang, Dubost, Mottini, Liu, Srinivasan,
  Zhong, Qian, Gao, and Cui]{hu2026scale}
Jiaming Hu, Yan Zheng, Shi Bo, Tian Wang, Florian Dubost, Alejandro Mottini,
  Junze Liu, Arvind Srinivasan, Kai Zhong, Kun Qian, Sharon Gao, and Qingjun
  Cui.
\newblock Representation geometry matters for planning with {JEPA} world
  models.
\newblock \emph{arXiv preprint arXiv:2608.16287}, 2026.

\bibitem[Huang et~al.(2026)Huang, Ding, Wan, Liu, Zhang, Zhang, Chen, Zhang,
  and Huang]{huang2026trajlewm}
Xiaodi Huang, Ziyi Ding, Jingtian Wan, Yuchen Liu, Yuan Zhang, Xiao-Ping Zhang,
  Jiayu Chen, Zhang Zhang, and Tao Huang.
\newblock {Traj-LeWM}: Path-aware world-model planning via latent trajectory
  cost.
\newblock \emph{arXiv preprint arXiv:2608.14125}, 2026.

\bibitem[Ivrii(2016)]{ivrii2016weyl}
Victor Ivrii.
\newblock 100 years of {W}eyl's law.
\newblock \emph{Bulletin of Mathematical Sciences}, 6\penalty0 (3):\penalty0
  379--452, 2016.

\bibitem[Janner et~al.(2019)Janner, Fu, Zhang, and Levine]{janner2019mbpo}
Michael Janner, Justin Fu, Marvin Zhang, and Sergey Levine.
\newblock When to trust your model: Model-based policy optimization.
\newblock In \emph{NeurIPS}, 2019.

\bibitem[Jing et~al.(2022)Jing, Vincent, LeCun, and Tian]{jing2022dimensional}
Li Jing, Pascal Vincent, Yann LeCun, and Yuandong Tian.
\newblock Understanding dimensional collapse in contrastive self-supervised
  learning.
\newblock In \emph{ICLR}, 2022.

\bibitem[Kumar et~al.(2022)Kumar, Hong, Singh, and Levine]{kumar2022prefer}
Aviral Kumar, Joey Hong, Anikait Singh, and Sergey Levine.
\newblock Should {I} run offline reinforcement learning or behavioral cloning?
\newblock In \emph{ICLR}, 2022.

\bibitem[Kurutach et~al.(2018)Kurutach, Clavera, Duan, Tamar, and
  Abbeel]{kurutach2018metrpo}
Thanard Kurutach, Ignasi Clavera, Yan Duan, Aviv Tamar, and Pieter Abbeel.
\newblock Model-ensemble trust-region policy optimization.
\newblock In \emph{ICLR}, 2018.

\bibitem[Le(2026)]{le2026urjepa}
Triet~M. Le.
\newblock {UR-JEPA}: Uniform rectifiability as a regularizer for
  joint-embedding predictive architectures.
\newblock \emph{arXiv preprint arXiv:2606.01443}, 2026.

\bibitem[LeCun(2022)]{lecun2022path}
Yann LeCun.
\newblock A path towards autonomous machine intelligence.
\newblock OpenReview preprint, 2022.

\bibitem[Li et~al.(2026{\natexlab{a}})Li, Wang, Qiu, Xiong, Fang, Liu, Yang,
  and Liu]{li2026reachability}
Liangyu Li, Shengzhi Wang, Libin Qiu, Mingliang Xiong, Wen Fang, Mingqing Liu,
  Jun Yang, and Qingwen Liu.
\newblock World model control by trajectory reachability models: From latent
  distance to task progress.
\newblock \emph{arXiv preprint arXiv:2605.22164}, 2026{\natexlab{a}}.

\bibitem[Li et~al.(2026{\natexlab{b}})Li, Li, Maeda, Ogawa, and
  Haseyama]{li2026rcaux}
Wenyuan Li, Guang Li, Keisuke Maeda, Takahiro Ogawa, and Miki Haseyama.
\newblock Predictive but not plannable: {RC-aux} for latent world models.
\newblock In \emph{NeurIPS}, 2026{\natexlab{b}}.

\bibitem[Liu et~al.(2026{\natexlab{a}})Liu, Wu, Wen, You, Zhang, Hao, Lin, and
  Su]{liu2026djepa}
Shuaijun Liu, Chengyu Wu, Qifu Wen, Feiyang You, Chenglong Zhang, Shuyang Hao,
  Xi Lin, and Ningxin Su.
\newblock {D-JEPA}: A decision-aligned latent world model.
\newblock \emph{arXiv preprint arXiv:2609.24749}, 2026{\natexlab{a}}.

\bibitem[Liu et~al.(2026{\natexlab{b}})Liu, Fang, Wu, Gao, and
  Li]{liu2026aimshort}
Xvyuan Liu, Jianjie Fang, Wei Wu, Chen Gao, and Yong Li.
\newblock Aim short to reach far: Your frozen world model can plan better than
  you think.
\newblock \emph{arXiv preprint arXiv:2609.30036}, 2026{\natexlab{b}}.

\bibitem[Ma et~al.(2023)Ma, Sodhani, Jayaraman, Bastani, Kumar, and
  Zhang]{ma2023vip}
Yecheng~Jason Ma, Shagun Sodhani, Dinesh Jayaraman, Osbert Bastani, Vikash
  Kumar, and Amy Zhang.
\newblock {VIP}: Towards universal visual reward and representation via
  value-implicit pre-training.
\newblock In \emph{ICLR}, 2023.

\bibitem[Maes et~al.(2026{\natexlab{a}})Maes, Le~Lidec, Facury, Massaudi,
  Chaurasia, Capuano, Gao, Gillin, Haramati, Scieur, LeCun, and
  Balestriero]{maes2026stableworldmodel}
Lucas Maes, Quentin Le~Lidec, Luiz Facury, Nassim Massaudi, Ayush Chaurasia,
  Francesco Capuano, Richard Gao, Taj Gillin, Dan Haramati, Damien Scieur, Yann
  LeCun, and Randall Balestriero.
\newblock stable-worldmodel: A platform for reproducible world modeling
  research and evaluation.
\newblock \emph{arXiv preprint arXiv:2605.21800}, 2026{\natexlab{a}}.

\bibitem[Maes et~al.(2026{\natexlab{b}})Maes, Le~Lidec, Scieur, LeCun, and
  Balestriero]{maes2026lewm}
Lucas Maes, Quentin Le~Lidec, Damien Scieur, Yann LeCun, and Randall
  Balestriero.
\newblock {LeWorldModel}: Stable end-to-end joint-embedding predictive
  architecture from pixels.
\newblock \emph{arXiv preprint arXiv:2603.19312}, 2026{\natexlab{b}}.

\bibitem[Masip et~al.(2026)Masip, Swinnen, Du, Detry, and
  Tuytelaars]{masip2026ffjepa}
Sergi Masip, Jonathan Swinnen, Yurui Du, Renaud Detry, and Tinne Tuytelaars.
\newblock {FF-JEPA}: Action-free task-conditioned subgoal learning for
  long-horizon planning with latent world models.
\newblock \emph{arXiv preprint arXiv:2606.09311}, 2026.

\bibitem[McNemar(1947)]{mcnemar1947}
Quinn McNemar.
\newblock Note on the sampling error of the difference between correlated
  proportions or percentages.
\newblock \emph{Psychometrika}, 12\penalty0 (2):\penalty0 153--157, 1947.

\bibitem[Nguyen et~al.(2026)Nguyen, Xu, and Huang]{nguyen2026latentgeometry}
Hoang Nguyen, Xiaohao Xu, and Xiaonan Huang.
\newblock Latent geometry beyond search: Amortizing planning in world models.
\newblock \emph{arXiv preprint arXiv:2605.08732}, 2026.

\bibitem[Oberweger et~al.(2026)Oberweger, Schwingshackl, and
  Murschitz]{oberweger2026pointcloud}
Fabio~F. Oberweger, Michael Schwingshackl, and Markus Murschitz.
\newblock Does latent planning survive point clouds? {A}ction-conditioned
  {JEPA} world models for geometric observations and goals.
\newblock \emph{arXiv preprint arXiv:2608.29434}, 2026.

\bibitem[Park et~al.(2024{\natexlab{a}})Park, Frans, Levine, and
  Kumar]{park2024bottleneck}
Seohong Park, Kevin Frans, Sergey Levine, and Aviral Kumar.
\newblock Is value learning really the main bottleneck in offline {RL}?
\newblock In \emph{NeurIPS}, 2024{\natexlab{a}}.

\bibitem[Park et~al.(2024{\natexlab{b}})Park, Kreiman, and
  Levine]{park2024hilp}
Seohong Park, Tobias Kreiman, and Sergey Levine.
\newblock Foundation policies with {H}ilbert representations.
\newblock In \emph{ICML}, 2024{\natexlab{b}}.

\bibitem[Park et~al.(2025)Park, Frans, Eysenbach, and Levine]{park2025ogbench}
Seohong Park, Kevin Frans, Benjamin Eysenbach, and Sergey Levine.
\newblock {OGBench}: Benchmarking offline goal-conditioned {RL}.
\newblock In \emph{ICLR}, 2025.

\bibitem[Ross et~al.(2011)Ross, Gordon, and Bagnell]{ross2011dagger}
St{\'e}phane Ross, Geoffrey~J. Gordon, and J.~Andrew Bagnell.
\newblock A reduction of imitation learning and structured prediction to
  no-regret online learning.
\newblock In \emph{AISTATS}, 2011.

\bibitem[Sermanet et~al.(2018)Sermanet, Lynch, Chebotar, Hsu, Jang, Schaal, and
  Levine]{sermanet2018tcn}
Pierre Sermanet, Corey Lynch, Yevgen Chebotar, Jasmine Hsu, Eric Jang, Stefan
  Schaal, and Sergey Levine.
\newblock Time-contrastive networks: Self-supervised learning from video.
\newblock In \emph{ICRA}, 2018.

\bibitem[Sikchi et~al.(2021)Sikchi, Zhou, and Held]{sikchi2021loop}
Harshit Sikchi, Wenxuan Zhou, and David Held.
\newblock Learning off-policy with online planning.
\newblock In \emph{CoRL}, 2021.

\bibitem[Silver et~al.(2018)Silver, Hubert, Schrittwieser, Antonoglou, Lai,
  Guez, Lanctot, Sifre, Kumaran, Graepel, Lillicrap, Simonyan, and
  Hassabis]{silver2018alphazero}
David Silver, Thomas Hubert, Julian Schrittwieser, Ioannis Antonoglou, Matthew
  Lai, Arthur Guez, Marc Lanctot, Laurent Sifre, Dharshan Kumaran, Thore
  Graepel, Timothy Lillicrap, Karen Simonyan, and Demis Hassabis.
\newblock A general reinforcement learning algorithm that masters chess, shogi,
  and {Go} through self-play.
\newblock \emph{Science}, 362\penalty0 (6419):\penalty0 1140--1144, 2018.

\bibitem[Singh(2026)]{singh2026evaluation}
Joyjeet Singh.
\newblock The evaluation protocol determines the result: An independent
  reproduction of {LeWorldModel} on {TwoRoom}.
\newblock \emph{arXiv preprint arXiv:2608.10145}, 2026.

\bibitem[Smith and Winkler(2006)]{smith2006optimizer}
James~E. Smith and Robert~L. Winkler.
\newblock The optimizer's curse: Skepticism and postdecision surprise in
  decision analysis.
\newblock \emph{Management Science}, 52\penalty0 (3):\penalty0 311--322, 2006.

\bibitem[Sobal et~al.(2025)Sobal, Zhang, Cho, Balestriero, Rudner, and
  LeCun]{sobal2025pldm}
Vlad Sobal, Wancong Zhang, Kyunghyun Cho, Randall Balestriero, Tim G.~J.
  Rudner, and Yann LeCun.
\newblock Learning from reward-free offline data: A case for planning with
  latent dynamics models.
\newblock In \emph{NeurIPS}, 2025.

\bibitem[Sprekeler(2011)]{sprekeler2011sfa}
Henning Sprekeler.
\newblock On the relation of slow feature analysis and {L}aplacian eigenmaps.
\newblock \emph{Neural Computation}, 23\penalty0 (12):\penalty0 3287--3302,
  2011.

\bibitem[Sun et~al.(2026)Sun, Geng, Du, Xu, Wang, Liu, Wang, Yang, Huang, Luo,
  Chen, Zhang, Hong, Wang, Zhu, Feng, Wang, Dong, Zhao, and
  Zhang]{sun2026intact}
Junhan Sun, Qizhao Geng, Jiawei Du, Haoyan Xu, Yuchen Wang, Mingzhe Liu,
  Qiaozhi Wang, Guangxin Yang, Zengxiang Huang, Haoyang Luo, Jianjie Chen,
  Haifeng Zhang, Zhengdong Hong, Jingjing Wang, Yuke Zhu, Yigui Feng, Zhexiong
  Wang, Fanrong Dong, Hao Zhao, and Guofeng Zhang.
\newblock {INTACT}: Isomorphic intent-to-action learning for search-free world
  models.
\newblock \emph{arXiv preprint arXiv:2607.26056}, 2026.

\bibitem[Tassa et~al.(2018)Tassa, Doron, Muldal, Erez, Li, de~Las~Casas,
  Budden, Abdolmaleki, Merel, Lefrancq, Lillicrap, and
  Riedmiller]{tassa2018dmc}
Yuval Tassa, Yotam Doron, Alistair Muldal, Tom Erez, Yazhe Li, Diego de
  Las~Casas, David Budden, Abbas Abdolmaleki, Josh Merel, Andrew Lefrancq,
  Timothy Lillicrap, and Martin Riedmiller.
\newblock {DeepMind} control suite.
\newblock \emph{arXiv preprint arXiv:1801.00690}, 2018.

\bibitem[Terver et~al.(2025)Terver, Yang, Ponce, Bardes, and
  LeCun]{terver2025jepawm}
Basile Terver, Tsung-Yen Yang, Jean Ponce, Adrien Bardes, and Yann LeCun.
\newblock What drives success in physical planning with joint-embedding
  predictive world models?
\newblock \emph{arXiv preprint arXiv:2512.24497}, 2025.

\bibitem[von Luxburg et~al.(2014)von Luxburg, Radl, and
  Hein]{vonluxburg2014hitting}
Ulrike von Luxburg, Agnes Radl, and Matthias Hein.
\newblock Hitting and commute times in large random neighborhood graphs.
\newblock \emph{Journal of Machine Learning Research}, 15\penalty0
  (52):\penalty0 1751--1798, 2014.

\bibitem[Wang et~al.(2023{\natexlab{a}})Wang, Zhou, Feng, Hooi, and
  Wang]{wang2023ralaprep}
Kaixin Wang, Kuangqi Zhou, Jiashi Feng, Bryan Hooi, and Xinchao Wang.
\newblock Reachability-aware {L}aplacian representation in reinforcement
  learning.
\newblock In \emph{ICML}, 2023{\natexlab{a}}.

\bibitem[Wang et~al.(2023{\natexlab{b}})Wang, Torralba, Isola, and
  Zhang]{wang2023qrl}
Tongzhou Wang, Antonio Torralba, Phillip Isola, and Amy Zhang.
\newblock Optimal goal-reaching reinforcement learning via quasimetric
  learning.
\newblock In \emph{ICML}, 2023{\natexlab{b}}.

\bibitem[Williams et~al.(2017)Williams, Wagener, Goldfain, Drews, Rehg, Boots,
  and Theodorou]{williams2017mppi}
Grady Williams, Nolan Wagener, Brian Goldfain, Paul Drews, James~M. Rehg, Byron
  Boots, and Evangelos~A. Theodorou.
\newblock Information theoretic {MPC} for model-based reinforcement learning.
\newblock In \emph{ICRA}, 2017.

\bibitem[Wiskott and Sejnowski(2002)]{wiskott2002sfa}
Laurenz Wiskott and Terrence~J. Sejnowski.
\newblock Slow feature analysis: Unsupervised learning of invariances.
\newblock \emph{Neural Computation}, 14\penalty0 (4):\penalty0 715--770, 2002.

\bibitem[Wu et~al.(2019)Wu, Tucker, and Nachum]{wu2019laplacian}
Yifan Wu, George Tucker, and Ofir Nachum.
\newblock The {L}aplacian in {RL}: Learning representations with efficient
  approximations.
\newblock In \emph{ICLR}, 2019.

\bibitem[Zhang et~al.(2026)Zhang, Terver, Zholus, Chitnis, Sutaria, Assran,
  Balestriero, Bar, LeCun, and Ballas]{zhang2026hwm}
Wancong Zhang, Basile Terver, Artem Zholus, Soham Chitnis, Harsh Sutaria, Mido
  Assran, Randall Balestriero, Amir Bar, Yann LeCun, and Nicolas Ballas.
\newblock Hierarchical planning with latent world models.
\newblock \emph{arXiv preprint arXiv:2604.03208}, 2026.

\bibitem[Zhou et~al.(2025)Zhou, Pan, LeCun, and Pinto]{zhou2025dinowm}
Gaoyue Zhou, Hengkai Pan, Yann LeCun, and Lerrel Pinto.
\newblock {DINO-WM}: World models on pre-trained visual features enable
  zero-shot planning.
\newblock In \emph{ICML}, 2025.

\end{thebibliography}
}

\ifdefined\withsupp
  \clearpage
\maketitlesupplementary

\section{Implementation details}
\label{sec:s_impl}
Model: the \lewm encoder is a ViT-tiny with patch size 14 on $224{\times}224$ frames.
Budgets of the start--goal settings, with $T=50$ on PushT and $T=25$ elsewhere: \Off $2T$ steps; \Pthree and \Pten $2T{+}3$ and $2T{+}10$; \Cross $4T$; \Far twice the goal offset ($3T$ on PushT, $4T$ elsewhere).
Statistics: error bars are Wilson 95\% intervals~[S1,\,S2]; with a paired McNemar test, ``$a{:}b$'' counts the episodes solved only by the first or only by the second method.
Hardware: one RTX 6000D (follow-up rows marked in the tables and the TwoRoom cells of the oracle row of the main table: one RTX 3090); official CEM settings with \texttt{batch\_size}=1 (larger batches changed results on Reacher).
Slow-feature basis: 20k latent frames from training trajectories, one action block as the time step.
Prior: MLP on frozen embeddings, diagonal Gaussian over 25 actions, 40k steps, hindsight goals $k\in[5,k_{\max}]$ steps ahead ($k_{\max}=75$ on PushT, 50 elsewhere). We call its execution imitation also on the non-expert data of TwoRoom and Reacher. Planning from the prior keeps the default initial CEM variance.
The prior does not memorize the evaluation episodes: trained on the even-numbered PushT episodes only, it solves 72.6\% of the \Off episodes from seen and 68.0\% of those from unseen trajectories ($p=0.28$, Fisher).
Cross-trajectory goals: the goal comes from another evaluation episode, by a random derangement of the episodes.
On-policy rounds (PushT): collection seeds from 101; per round 20 runs $\times$ 50 episodes (R7--10: 30 runs); settings per round: R1 \Off$\times$20; R2 \Off/\Cross $\times$10; R3 \Cross$\times$20; R4 \Cross/\Pthree $\times$10; R5 \Off 7, \Pthree 7, \Cross 6; R6 \Off/\Pthree $\times$10; R7--10 \Off/\Cross/\Pthree $\times$10 (R10 only for \cref{tab:s_rounds}).
Collection planner of round $k{+}1$: $P_k$ with $\pi_k$, which is the prior $\pi_0$ of \cref{sec:prior} in R1--4 and a distilled prior in R5--10. Every collection and evaluation planner uses a single predictor.
Fine-tuning: from the official checkpoint, 2 epochs, lr $2{\times}10^{-4}$, 25\% on-policy clips per batch.
Other tasks: 3 rounds (R1 official + prior, R2 $P_1$ + $\pi_1$, R3 $P_2$ + $\pi_2$).

\Cref{alg:pfi} gives the pseudo-code of the planner (\cref{sec:method}).

\begin{algorithm}[t]
\caption{Planning from Imitation}
\label{alg:pfi}
\small
\begin{algorithmic}[1]
\Require frozen encoder $E$, official predictor $P_0$, training trajectories $\mathcal{D}$, number of rounds $K$
\State $\{\lambda_i, v_i\} \gets$ slow-feature basis of $\mathcal{D}$ \Comment{\cref{eq:sfa}}
\State $\pi_0 \gets$ behavior cloning on $\mathcal{D}$ \Comment{\cref{eq:bc}}
\For{$k = 0,\dots,K-1$} \Comment{round $k{+}1$; $\mathcal{D}_{-1}=\emptyset$}
  \State $\mathcal{D}_{k} \gets \mathcal{D}_{k-1}\cup{}$segments executed by \textsc{Plan} with $P_k,\pi_k$
  \State $P_{k+1} \gets$ fine-tune $P_0$ on $\mathcal{D}\cup\mathcal{D}_{k}$ \Comment{prediction loss}
  \State $\pi_{k+1} \gets$ behavior cloning on $\mathcal{D}\cup\mathcal{D}_{k}$ \Comment{PushT: $k\ge3$}
\EndFor
\State \Return \textsc{Plan} with $P_K,\pi_K$
\Statex
\Function{Plan}{$o_t, o_g$} \Comment{one replanning step}
  \State $z \gets E(o_t)$;\; $g \gets E(o_g)$;\; $\mu \gets$ mean of $\pi(\cdot\mid z,g)$
  \For{30 iterations}
    \State sample 300 plans $a_{1:H}\sim\mathcal{N}(\mu,\sigma^2)$
    \State keep the 30 with the lowest $d_2^2(P(z,a_{1:H}),g)$ \Comment{\cref{eq:cost}}
    \State refit $\mu,\sigma$ to the kept plans
  \EndFor
  \State execute the selected plan (25 actions)
\EndFunction
\end{algorithmic}
\end{algorithm}

\Cref{tab:s_cost} lists the interaction and training cost of the on-policy rounds.
Each replanning step executes one plan and replays the 8 lowest-cost candidates of the last CEM iteration from the true state (25 steps each).
The replay is not needed (\cref{sec:s_noreplay}); without it, the cost is the executed column only.
Training times are wall-clock on one RTX 6000D that ran other jobs at the same time, so they are upper bounds.

\begin{table}[h]
\centering\footnotesize\setlength{\tabcolsep}{2.5pt}
\begin{tabular}{lcccccc}
\toprule
Task & Rounds & Episodes & Executed & Replayed & Data & Training \\
\midrule
PushT & 9 & 10{,}500 & 0.91M & 7.26M & 2.34M & 1.9\,h \\
Cube & 3 & 3{,}000 & 0.10M & 0.78M & 2.01M & 0.8\,h \\
Reacher & 3 & 3{,}000 & 0.14M & 1.14M & 2.01M & 0.8\,h \\
TwoRoom & 3 & 2{,}950 & 0.08M & 0.62M & 0.92M & 0.5\,h \\
\bottomrule
\end{tabular}
\caption{Cost of the on-policy rounds of Ours. Executed and replayed environment steps over all collection runs; data = training trajectories, in frames; training = predictor fine-tuning, prior training, and segment building, summed over rounds.}
\label{tab:s_cost}
\end{table}

\section{Tasks and training data}
\label{sec:s_data}
All experiments use the four data sets released with \lewm, without changes.
\Cref{tab:s_data} lists their size and how far a trajectory moves in 5, 25, and 50 steps.
\Cref{fig:s_tasks} shows one start per task with the frames 25 and 50 steps later.
The frame 25 steps later is the goal of the official setting on TwoRoom, Cube, and Reacher.
The frame 50 steps later is the far goal on these tasks and the official goal on PushT.

The encoder is the official checkpoint of each task and stays frozen.
\Cref{tab:s_components} lists the data behind every other component.
The on-policy data come from the planner in the simulator, with collection seeds that differ from the evaluation seeds (\cref{tab:s_cost}).

\paragraph{Far pairs.}
The training trajectories already contain far pairs of states.
On TwoRoom, the farthest state of a trajectory lies a median of 148 pixels from its start along the shortest path.
In 22\% of the trajectories it lies at least 175 pixels away, as far as the farthest band of \cref{sec:s_bands}, and 87\% of the trajectories visit both rooms.
Neither the prediction loss of \lewm nor the slow-feature basis compares such pairs.
The loss compares the predicted latent with the latent one action block later, and the basis uses differences across one action block, in which the agent moves a median of 13 pixels.
This suggests that the far goals need no additional data.
They need a cost that still orders states that are far apart, and the \sfa cost obtains it from the same one-block differences.

\begin{figure*}[t]
  \centering
  \includegraphics[width=\textwidth]{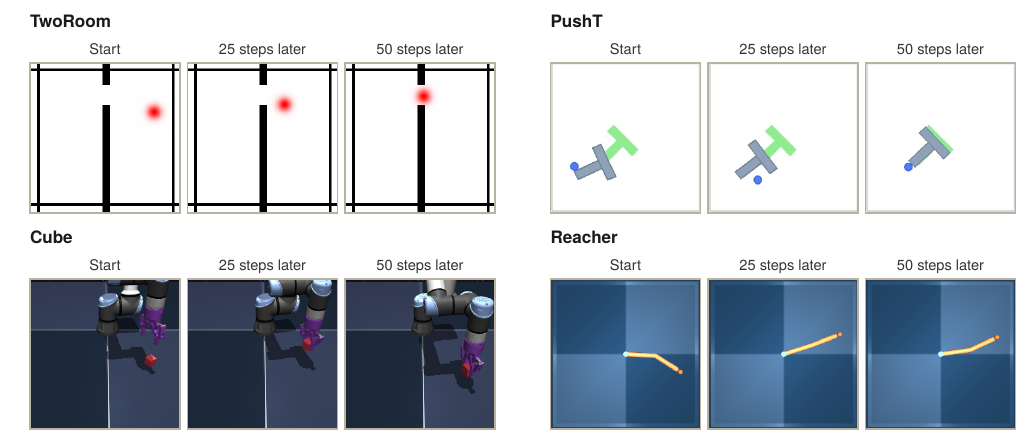}
  \caption{\textbf{Tasks and goal offsets.} For each task, one start of a training trajectory and the frames 25 and 50 steps later, as stored in the data sets. In an evaluation episode the later frame is the goal image. Each pair is the one among the first 200 trajectories whose displacement is closest to the medians of \cref{tab:s_data}. The green T in the PushT frames is part of the rendering at a fixed pose.}
  \label{fig:s_tasks}
\end{figure*}

\begin{table*}[t]
\centering\footnotesize\setlength{\tabcolsep}{6pt}
\begin{tabular}{lrrclccc}
\toprule
 & & & & & \multicolumn{3}{c}{\textbf{Median displacement after}} \\
\cmidrule(lr){6-8}
Task & Trajectories & Frames & Steps per trajectory & Displacement of & 5 steps & 25 steps & 50 steps \\
\midrule
TwoRoom & 10{,}000 & 0.92M & 31--101 & Agent along the shortest path, in pixels & 13 & 43 & 78 \\
PushT & 18{,}685 & 2.34M & 49--246 & Block position, in pixels & 0.1 & 25 & 68 \\
 & & & & Block angle, in degrees & 0.1 & 11 & 32 \\
Cube & 10{,}000 & 2.01M & 201 & Cube position, in cm & 0.0 & 9.6 & 15.6 \\
Reacher & 10{,}000 & 2.01M & 201 & Largest joint rotation, in rad & 0.23 & 0.57 & 0.81 \\
\bottomrule
\end{tabular}
\caption{The four training data sets. The last three columns give the median displacement between two frames of one trajectory that are 5, 25, or 50 steps apart. Five steps are one action block, the time step of the predictor and of the slow-feature basis. On PushT and Cube the object hardly moves in more than half of the 5-step pairs.}
\label{tab:s_data}
\end{table*}

\begin{table}[t]
\centering\footnotesize\setlength{\tabcolsep}{4pt}
\begin{tabular}{@{}lp{0.72\linewidth}@{}}
\toprule
Component & Data \\
\midrule
Encoder & Official checkpoint, frozen. \\
Predictor & Fine-tuned from the official checkpoint. Each batch holds 75\% clips of the training trajectories and 25\% on-policy clips. \\
\sfa cost & 20k frames of the training trajectories. Only differences across one action block enter. \\
Prior & Training trajectories, with goals 5 to 75 steps ahead on PushT and 5 to 50 steps elsewhere. \\
Distilled prior & Training trajectories and executed planner trajectories in equal parts, with goals up to 200 steps ahead on PushT and 100 steps elsewhere. \\
\bottomrule
\end{tabular}
\caption{Data behind each component of Ours. Executed alone, the prior is the imitation reference of the paper.}
\label{tab:s_components}
\end{table}

\section{Cube: episodes that require moving the cube}
\label{sec:s_cube}
About one third of the official Cube episodes are solved at the start (the cube is already within 4\,cm of the goal; \Off, \Pthree, \Pten: 172 of 500; \Far: 16\%; \Cross: 1\%), as also noted by~\cite{sun2026intact}. The main table counts all episodes.
\Cref{tab:s_cube} repeats the Cube block of the main table on the other episodes.

\begin{table}[t]
\centering\small\setlength{\tabcolsep}{3pt}
\begin{tabular}{lccccc}
\toprule
Cube (moving episodes) & Off. & P3 & P10 & Cross & Far \\
\midrule
LeWM, latent $L_2$ & 47.0 & 31.1 & 21.3 & 15.2 & 41.9 \\
LeWM, \sfa & 64.9 & 37.8 & 22.3 & 55.8 & 56.9 \\
Prior only & 97.6 & 51.5 & 28.0 & 91.1 & 92.8 \\
LeWM + \sfa + prior & 83.5 & 49.7 & 30.8 & 66.5 & 62.7 \\
Ours & 91.8 & 53.4 & 34.8 & 69.4 & 72.2 \\
\textcolor{gray}{Oracle predictor (5 seeds)} & \textcolor{gray}{99.4} & \textcolor{gray}{69.1} & \textcolor{gray}{46.1} & \textcolor{gray}{88.6} & \textcolor{gray}{89.9} \\
\bottomrule
\end{tabular}
\caption{Cube success (\%) on episodes whose start cube is more than 4\,cm from the goal.}
\label{tab:s_cube}
\end{table}

\section{Choice of the weight exponent}
\label{sec:s_beta}
\Cref{fig:s_beta} varies $\beta$ in the slow-feature cost (\cref{eq:cost}) with the official predictor and no prior.
$\beta=2$ is best on TwoRoom far goals and on PushT; $\beta=0$, the whitened distance, is worse than latent $L_2$.
On PushT \Off, $\beta=2$ gives 52.8\%, against 47.8\% for $\beta=1$ ($p=0.021$) and 43.4\% for $\beta=3$ ($p<10^{-4}$).
We fixed $\beta=2$ before these scans, from a TwoRoom probe that compares latent and geodesic distances on a grid of agent positions (no planning, no evaluation episodes).
On TwoRoom, the four leading slowness values are 0.042, 0.081, 0.140, and 0.198, almost linear in $k$ as Weyl's law predicts for $d=2$; the first slow feature indicates the room, and the second correlates with the vertical position ($r=-0.97$).
The 8 slowest directions carry 10\% of the latent variance.
The log-log slope of the slowness spectrum over ranks 2--32 gives the intrinsic dimension $\hat d=2/\text{slope}$: 2.2 (TwoRoom), 2.1 (Reacher), 3.4 (PushT), and 4.5 (Cube).

\paragraph{Why $\beta^\ast\approx1+d/2$.}
Model the slow features as unit-variance Laplacian eigenfunctions $\phi_k$ on a $d$-dimensional state manifold.
The slowness $\lambda_k$ of $\phi_k$ is its Dirichlet energy, which grows as $\lambda_k\propto k^{2/d}$ (Weyl's law), so the density of directions is $dN\propto\lambda^{d/2-1}d\lambda$, and $\phi_k$ varies on a length scale of about $\lambda_k^{-1/2}$.
For two states at distance $r$, $(\phi_k(x)-\phi_k(y))^2\approx\lambda_k r^2$ if $r\ll\lambda_k^{-1/2}$, and it is of order 1 (decorrelated) if $r\gg\lambda_k^{-1/2}$.
With $\lambda_r=r^{-2}$, the cost of \cref{eq:cost} is then, up to constants,
\begin{equation*}
d_\beta^2(r)\approx r^2\!\int_{\lambda_{\min}}^{\lambda_r}\!\lambda^{1-\beta}\,dN+\int_{\lambda_r}^{\lambda_{\max}}\!\lambda^{-\beta}\,dN ,
\end{equation*}
where $\lambda_{\min}$ and $\lambda_{\max}$ are the slowness of the slowest and of the fastest of the $D$ effective directions.
For $d/2<\beta<1+d/2$ and $\lambda_{\min}\ll\lambda_r\ll\lambda_{\max}$ both terms scale as $r^{2\beta-d}$, so $d_\beta\propto r^{\beta-d/2}$: the cost grows with distance, but sublinearly, and far goals are compressed.
For $\beta\le d/2$ the second term is dominated by the fastest directions and hardly depends on $r$: the cost saturates ($\beta=0$ is the whitened distance).
On a manifold of size $L$, the $k$-th feature varies on a length scale of about $L\,k^{-1/d}$ and the fastest of the $D$ effective directions on about $L\,D^{-1/d}$; a few times farther apart, most coordinates are decorrelated, and the unweighted distance saturates.
For $\beta>1+d/2$ the first term is dominated by the slowest directions: the cost grows linearly, but only a few directions carry it.
$\beta^\ast=1+d/2$ is the boundary: the cost grows linearly in $r$ (up to a logarithm), and every scale of $\lambda$ contributes equally.
The argument assumes diffusive dynamics on a manifold without bottlenecks; with $\hat d=3.4$ it predicts $\beta^\ast\approx2.7$ on PushT, where $\beta=2$ is best.

\begin{figure}[t]
  \centering
  \includegraphics[width=\linewidth]{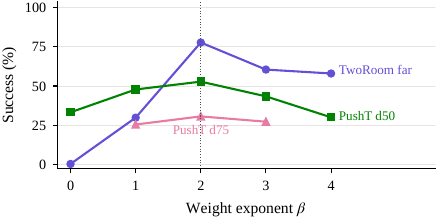}
  \caption{Success (\%) against the weight exponent $\beta$ (500 episodes per point on PushT, 600 on TwoRoom). $\beta=0$ is the whitened distance. Latent $L_2$: 1.7 (TwoRoom far), 42.8 (PushT d50), 20.2 (PushT d75).}
  \label{fig:s_beta}
\end{figure}

\section{Length scales of the latent directions}
\label{sec:s_scales}
The argument of \cref{sec:s_beta} gives every direction of the slow-feature basis a length scale.
\Cref{fig:s_slow} measures these scales on TwoRoom for all 192 directions of the official \lewm latent.
For direction $k$ with feature $\phi_k$, we average $(\phi_k(x)-\phi_k(y))^2$ over 5.8M pairs of training frames and bin the pairs by the shortest-path distance between the two agent positions.
Half of the pairs are random, and half lie on one trajectory at most 11 steps apart, which covers the short distances.
Every feature has unit variance, so the average is 2 for independent frames.
We define the length scale $\ell_k$ as the distance at which the average reaches 1.

The two slowest directions are the room and the vertical position of \cref{sec:s_beta}, with length scales of 68 and 60 pixels.
Over ranks 2--32 the length scale falls as $k^{-0.56}$, close to the $k^{-1/2}$ that Weyl's law gives for $d=2$.
The slowness also predicts the length scale without a fit.
For two frames closer than $\ell_k$, the squared difference grows as $\lambda_k(r/s)^2$, where $s=15$ pixels is the root-mean-square displacement per action block, so that $\ell_k\approx s/\sqrt{\lambda_k}$.
For the 29 directions with $\lambda_k\le1$, the measured length scale is 0.93 to 1.29 times this estimate.
The 141 directions with $\lambda_k>1.5$ decorrelate within one action block.
Their slowness approaches 2, the value of a feature that is independent across one block, and their length scales of 2 to 9 pixels lie below the estimate.

Most of the latent variance lies in the fast directions.
The 148 directions with a length scale below 10 pixels carry 60\% of the variance, and the 182 directions below 30 pixels carry 87\%.
Only 2 directions, with 2.6\% of the variance, have a length scale above 50 pixels.
Beyond a few tens of pixels, the latent $L_2$ distance therefore changes only through a few directions with a small share of the variance.
This is consistent with its early saturation in \cref{fig:saturation}b, and it suggests why a weight of $\lambda_k^{-2}$ restores the order of far states.

\begin{figure*}[t]
  \centering
  \includegraphics[width=\textwidth]{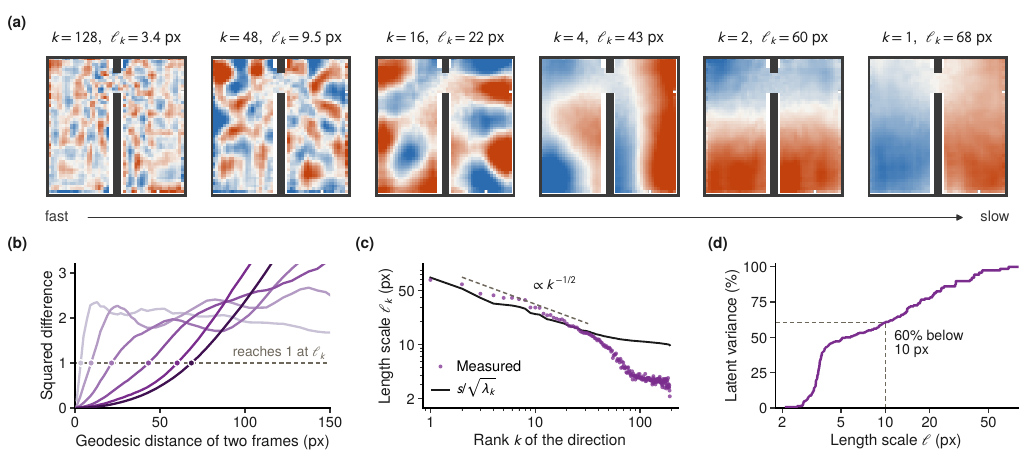}
  \caption{\textbf{Length scales of the latent directions} (TwoRoom, official \lewm encoder). (a)~Six of the 192 directions as a function of the agent position, from fast on the left to slow on the right. Red and blue are positive and negative values. (b)~Mean squared difference of the same six directions between two frames, against the shortest-path distance of the two agent positions. A dot marks the length scale $\ell_k$, at which the curve reaches 1. (c)~Length scale against the rank for all directions. The solid line is the estimate $s/\sqrt{\lambda_k}$ from the slowness, and the dashed line has slope $-1/2$. (d)~Share of the latent variance in the directions with a length scale below $\ell$.}
  \label{fig:s_slow}
\end{figure*}

\section{TwoRoom goals by distance}
\label{sec:s_bands}
\Cref{tab:s_bands} gives the numbers of \cref{fig:saturation}c.
The start is drawn uniformly from the free space, and the goal uniformly among the positions whose shortest-path distance from the start lies in the band.
The cross-room band keeps only pairs in different rooms.
These pairs do not come from the training trajectories.
The planner uses the official predictor without a prior and the CEM settings of \cref{alg:pfi}, in a vectorized re-implementation of the TwoRoom environment.
An episode is solved when the agent comes within 16 pixels of the goal, and the budget grows with the band.
Latent $L_2$ solves 85.5\% of the nearest band and 34.2\% of the next one.
The \sfa cost stays at most 6.1 points below the data-graph geodesic in every band, without the stored latents and the graph searches.

\begin{table}[t]
\centering\footnotesize\setlength{\tabcolsep}{2.6pt}
\resizebox{\linewidth}{!}{%
\begin{tabular}{@{}lccccc@{}}
\toprule
 & \multicolumn{4}{c}{\textbf{Distance band, in pixels}} & \textbf{Cross-room} \\
\cmidrule(lr){2-5}\cmidrule(lr){6-6}
Cost & 25--75 & 75--125 & 125--175 & 175--250 & 100--250 \\
\midrule
Latent $L_2$ & 85.5 & 34.2 & 14.2 & 1.7 & 16.5 \\
Learned temporal distance & 85.7 & 84.0 & 66.8 & 46.0 & 65.3 \\
Data-graph geodesic & 99.8 & 99.8 & 97.3 & 80.3 & 90.2 \\
\sfa & 99.5 & 97.3 & 91.2 & 77.8 & 84.2 \\
\midrule
Budget, in steps & 50 & 75 & 100 & 150 & 150 \\
\bottomrule
\end{tabular}}
\caption{TwoRoom success (\%) by the shortest-path distance between start and goal, with 600 pairs per cell. Read each column from top to bottom to compare the costs at one distance. The four costs also appear in the first block of \cref{tab:main}.}
\label{tab:s_bands}
\end{table}

\section{On-policy rounds: full table}
\label{sec:s_rounds}
\Cref{tab:s_rounds} and \cref{fig:s_rounds} report PushT success after every on-policy round, with the paired McNemar $p$ against round 9 (Ours).
We fixed the number of rounds before the reported runs: 9 on PushT, where a pilot run of the same pipeline showed no gain from a tenth round, and 3 on the other tasks to bound compute (from round 2 to round 3, collection success changes by at most 3.5 points). The pilot used evaluation seeds 1--10; any stopping round from 4 to 10 changes \Off success by at most 3.2 points.
\begin{table}[t]
\centering\small\setlength{\tabcolsep}{3pt}
\begin{tabular}{clccc}
\toprule
$k$ & Prior & Off. & P3 & Cross \\
\midrule
0 & Initial & 60.6 (6e-21) & 50.4 (2e-14) & 37.6 (7e-15) \\
1 & Initial & 77.6 (7e-4) & 62.0 (1e-4) & 46.2 (2e-7) \\
2 & Initial & 80.4 (0.035) & 62.8 (6e-4) & 52.6 (0.0093) \\
3 & Initial & 79.6 (0.0088) & 66.0 (0.026) & 52.2 (0.0036) \\
4 & Distilled & 81.4 (0.093) & 69.0 (0.48) & 58.0 (0.61) \\
5 & Distilled & 82.6 (0.32) & 67.4 (0.12) & 58.8 (0.86) \\
6 & Distilled & 82.6 (0.31) & 67.8 (0.2) & 62.6 (0.22) \\
7 & Distilled & 83.0 (0.37) & 69.4 (0.57) & 59.4 (1) \\
8 & Distilled & 82.8 (0.31) & 68.8 (0.37) & 60.6 (0.66) \\
9 & Distilled & 84.6 & 70.8 & 59.4 \\
10 & Distilled & 81.8 (0.14) & 71.6 (0.77) & 61.0 (0.54) \\
\bottomrule
\end{tabular}
\caption{PushT success (\%) per round (row $k$: planner $P_k$ with $\pi_k$), 500 episodes per cell; in brackets the paired McNemar $p$ against round 9 (Ours).}
\label{tab:s_rounds}
\end{table}

\begin{figure}[t]
  \centering
  \includegraphics[width=\linewidth]{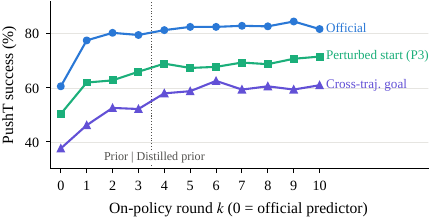}
  \caption{\textbf{On-policy rounds} (PushT, single predictor + prior, 500 episodes per point; \cref{tab:s_rounds}). Round 0 is the official predictor with the prior of \cref{sec:prior} (initial); round 9 is Ours. The first round gives the largest gain; switching to the distilled prior (round 4) raises cross-trajectory success again.}
  \label{fig:s_rounds}
\end{figure}

\section{On-policy rounds without replay}
\label{sec:s_noreplay}
We rerun the 9 PushT rounds of Ours with the same collection settings and seeds, and fine-tune each predictor only on the executed segments (round 9: 36{,}793 executed clips), without the 8 replayed candidates per replanning step.
The distilled priors are trained as before, on the executed trajectories.
\Cref{tab:s_noreplay} pairs the result with the original rounds on the same episodes.
No difference is significant, so the replay from the true state, and the resettable simulator it needs, can be dropped.

\begin{table}[t]
\centering\footnotesize\setlength{\tabcolsep}{2.6pt}
\begin{tabular}{llccccc}
\toprule
$k$ & & Off. & P3 & P10 & Cross & Far \\
\midrule
1 & No replay & 76.2 & 60.2 & -- & 48.8 & -- \\
  & With replay & 77.6 & 62.0 & -- & 46.2 & -- \\
  & $p$ & 0.54 & 0.46 & -- & 0.32 & -- \\
\midrule
4 & No replay & 80.8 & 67.6 & -- & 56.8 & -- \\
  & With replay & 81.4 & 69.0 & -- & 58.0 & -- \\
  & $p$ & 0.83 & 0.59 & -- & 0.67 & -- \\
\midrule
9 & No replay & 84.2 & 70.0 & 63.6 & 57.8 & 73.8 \\
  & With replay (Ours) & 84.6 & 70.8 & 61.6 & 59.4 & 74.2 \\
  & $p$ & 0.91 & 0.78 & 0.46 & 0.56 & 0.93 \\
\bottomrule
\end{tabular}
\caption{PushT success (\%) of the on-policy rounds with and without replaying the 8 lowest-cost CEM candidates from the true state (500 episodes per cell; $p$: paired McNemar on the same episodes). Round $k$: planner $P_k$ with $\pi_k$, as in \cref{tab:s_rounds}.}
\label{tab:s_noreplay}
\end{table}

\section{Ablations}
\label{sec:s_abl}
\Cref{tab:s_abl} lists the ablations of Ours on PushT (\cref{sec:exp_components}), each run on the same 500 episodes as Ours.
\begin{table}[t]
\centering\footnotesize\setlength{\tabcolsep}{3pt}
\begin{tabular}{lcc}
\toprule
Variant (PushT, 500 ep.) & Off. & P3 \\
\midrule
Ours & 84.6 & 70.8 \\
\midrule
Prior of \cref{sec:prior} instead of distilled & 83.8 & 67.6 \\
CEM 10 iterations & 84.2 & 71.4 \\
CEM 600 samples & 86.0 & 71.8 \\
Cost + 0.003 $L_2$ & 86.0 & 71.4 \\
Cost + 0.01 $L_2$ & 84.4 & 69.8 \\
Prior penalty $\lambda$=0.03 & 82.8 & 68.8 \\
Prior penalty $\lambda$=0.1 & 82.6 & 68.8 \\
Prior penalty $\lambda$=0.3 & 80.8 & 64.8$^\ast$ \\
Prior variance as CEM init. & 81.8 & 68.6 \\
\bottomrule
\end{tabular}
\caption{Ablations of Ours (PushT, 10 seeds). $^\ast$: paired $p<0.05$ against Ours on the same episodes ($\lambda$=0.3: \Off $p=0.076$, \Pthree $p=0.008$; all other rows $p\ge0.12$).}
\label{tab:s_abl}
\end{table}

\section{Pessimistic-ensemble baseline: disagreement weight}
\label{sec:s_mx}
We chose the disagreement weight $\beta_{\mathrm{dis}}$ per task on seeds 1--3: 0.5 on PushT, 1 on Cube, 0.5 on Reacher, and 0 on TwoRoom.
These seeds are also evaluation seeds, which favors this baseline.

\section{TD-JEPA cost head}
\label{sec:s_tdj}
We train the quasimetric head of TD-JEPA~\cite{bai2026tdjepa} with the released code on the frozen latents of the official LeWM encoder; the encoder is not retrained.
The head maps a latent through a linear layer (512 units), layer normalization, and GELU to a 128-dimensional symmetric part $u$ and a 128-dimensional asymmetric part $w$, and returns $\|u_s-u_g\|_2+\max_i\mathrm{relu}(w_{s,i}-w_{g,i})$.
Training regresses the number of action blocks between two frames of one episode (windows of 8 blocks, smooth-$L_1$ loss) and adds hinge negatives across episodes (margin 7); AdamW, learning rate $5{\times}10^{-5}$, weight decay $10^{-3}$, batch 128, 10 epochs.
On held-out pairs up to 40 blocks apart, the Spearman correlation between the head and the true block distance is 0.88 (PushT), 0.44 (Cube), 0.57 (Reacher), and 0.74 (TwoRoom).
Planning uses the CEM settings and episodes of all other rows. The cost is $w\,d(\hat z_H,g)+(1-w)\,\mathrm{mean}_t\,d(\hat z_t,g)$ over the predicted latents, with $w=1$ (the terminal cost of all rows of the main table) on every task; on Reacher, \cref{tab:s_tdj_re} also reports $w=0.3$, as in~\cite{bai2026tdjepa}.
These runs used an RTX 3090. As a check, the official predictor with \sfa on the 3090 reproduced 498 of the 500 episodes of the 6000D (Reacher, five settings, seeds 1--2).

\Cref{tab:s_tdj} compares the head with \sfa, alone and inside Ours.
\Cref{tab:s_tdj_re} separates the running cost from the head on Reacher: a running cost rewards plans that reach the goal early, and on Reacher it adds about 10 points to \sfa as well. With the same running cost, the head stays 3--5 points above \sfa on the official and perturbed starts and 16 points below it on cross-trajectory goals; inside Ours the two are not significantly different in any setting.
The main table uses the terminal cost for every row, the head included.

\begin{table*}[t]
\centering\footnotesize\setlength{\tabcolsep}{2.4pt}
\resizebox{\textwidth}{!}{%
\begin{tabular}{lccccc@{\hspace{6pt}}ccccc@{\hspace{6pt}}ccccc@{\hspace{6pt}}ccccc}
\toprule
 & \multicolumn{5}{c}{PushT} & \multicolumn{5}{c}{Cube} & \multicolumn{5}{c}{Reacher} & \multicolumn{5}{c}{TwoRoom} \\
\cmidrule(lr){2-6}\cmidrule(lr){7-11}\cmidrule(lr){12-16}\cmidrule(lr){17-21}
Method & Off. & P3 & P10 & Cross & Far & Off. & P3 & P10 & Cross & Far & Off. & P3 & P10 & Cross & Far & Off. & P3 & P10 & Cross & Far \\
\midrule
Official + TD-JEPA head & 54.0 & 42.6$^{+}$ & 35.8 & 22.0 & 36.4$^{+}$ & 74.0 & 56.6 & 48.6 & 38.2$^{-}$ & 54.6$^{-}$ & 84.4 & 84.0 & 83.0 & 49.4$^{-}$ & 97.6 & 100.0$^{+}$ & 100.0$^{+}$ & 100.0$^{+}$ & 93.8$^{-}$ & 96.0 \\
Official + \sfa & 52.8 & 36.2 & 32.6 & 20.6 & 30.6 & 77.0 & 59.2 & 48.8 & 56.4 & 64.0 & 81.2 & 81.0 & 80.6 & 62.0 & 97.4 & 96.4 & 97.0 & 97.2 & 96.2 & 97.4 \\
\midrule
Ours with the TD-JEPA head$^{\circ}$ & 87.0 & 71.2 & 62.2 & 58.4 & 75.8 & 94.0 & 71.2 & 55.2 & 66.6 & 75.6 & 96.0$^{+}$ & 95.2$^{+}$ & 95.4$^{+}$ & 65.6 & 100.0 & 100.0 & 100.0 & 100.0 & 99.8 & 100.0 \\
Ours (\sfa) & 84.6 & 70.8 & 61.6 & 59.4 & 74.2 & 94.6 & 69.4 & 57.0 & 69.8 & 76.8 & 87.0 & 85.2 & 83.2 & 64.6 & 99.2 & 100.0 & 100.0 & 100.0 & 100.0 & 100.0 \\
\bottomrule
\end{tabular}}
\caption{TD-JEPA cost head on the frozen LeWM latents (500 episodes per cell, same episodes as the main table). $^{+}$/$^{-}$: the head is significantly better / worse than \sfa in the row below (paired McNemar, $p<0.05$). Against the TD-JEPA head with the official predictor, Ours is significantly better in 13 of 20 cells and never significantly worse. $w=1$ (terminal cost) everywhere, except $^{\circ}$Reacher: $w=0.3$, against Ours with the terminal cost (same running cost: \cref{tab:s_tdj_re}).}
\label{tab:s_tdj}
\end{table*}

\begin{table}[t]
\centering\footnotesize\setlength{\tabcolsep}{3pt}
\begin{tabular}{lccccc}
\toprule
Reacher & Off. & P3 & P10 & Cross & Far \\
\midrule
Official + TD-JEPA head, terminal & 84.4 & 84.0 & 83.0 & 49.4 & 97.6 \\
Official + TD-JEPA head, $w{=}0.3$ & 95.4 & 95.2 & 93.4 & 48.2 & 99.6 \\
Official + \sfa, terminal & 81.2 & 81.0 & 80.6 & 62.0 & 97.4 \\
Official + \sfa, $w{=}0.3$ & 92.4 & 90.6 & 90.0 & 64.0 & 98.4 \\
\midrule
Ours + TD-JEPA head, $w{=}0.3$ & 96.0 & 95.2 & 95.4 & 65.6 & 100.0 \\
Ours, terminal & 87.0 & 85.2 & 83.2 & 64.6 & 99.2 \\
Ours, $w{=}0.3$ & 96.2 & 94.6 & 92.8 & 65.6 & 99.8 \\
\bottomrule
\end{tabular}
\caption{Running cost on Reacher ($w$ = weight of the terminal cost; $w{=}0.3$ adds 0.7 times the mean cost over the predicted latents). Paired $p$, official predictor: head vs.\ \sfa, both terminal: 0.16, 0.22, 0.33, $2{\times}10^{-11}$ (head worse), 1.0; head vs.\ \sfa with $w{=}0.3$: 0.024, 0.0032, 0.03, $8{\times}10^{-16}$ (head worse), 0.11; \sfa $w{=}0.3$ vs.\ terminal: $p\le1.1{\times}10^{-5}$ on Off., P3, P10; inside Ours, head vs.\ \sfa with $w{=}0.3$: $p\ge0.079$ in all settings.}
\label{tab:s_tdj_re}
\end{table}

\section{Reacher protocol}
The Reacher protocol starts each episode from a dataset state, including its joint velocities. One frame does not show the velocity, so the planner cannot account for it.
\Cref{tab:s_rest} repeats the official setting with the same start positions and the velocities set to zero.
All three planners gain 10--13 points; at rest, \sfa and $L_2$ are not different (20:26, $p=0.46$), and Ours stays above \sfa (32:14, $p=0.011$).
These runs used the RTX 3090 (\cref{sec:s_tdj}).

\begin{table}[h]
\centering\footnotesize\setlength{\tabcolsep}{4pt}
\begin{tabular}{lccc}
\toprule
Reacher, Off.\ & Dataset start & Start at rest & Paired \\
\midrule
\lewm, latent $L_2$ & 81.6 & 94.8 & 76:10, $p=10^{-13}$ \\
\lewm, \sfa & 81.2 & 93.6 & 79:17, $p=10^{-10}$ \\
Ours & 87.0 & 97.2 & 58:7, $p=4{\times}10^{-11}$ \\
\bottomrule
\end{tabular}
\caption{Reacher with the start velocities set to zero (500 episodes per cell, same episodes and start positions).}
\label{tab:s_rest}
\end{table}

\section{LeWM with 25-step goals}
\label{sec:s_goal25}
\lewm evaluates every task with the goal 25 steps ahead on the same trajectory and a budget of 50 steps.
\Cref{tab:s_goal25} reports this setting.
For TwoRoom, Cube, and Reacher our 500 episodes are the \Off column of the main table.
For PushT we ran them separately on an RTX 3090, where latent $L_2$ reproduces our 6000D run episode by episode.
With 500 episodes, latent $L_2$ on the released checkpoints matches the reported value on TwoRoom and is lower on Reacher, PushT, and Cube.

\paragraph{Reported values.}
The released configuration evaluates 50 episodes drawn with one fixed seed.
We reran it without changes on an RTX 3090.
On PushT it gives 94.0\%, close to the reported 96\%, whereas our ten other draws of 50 episodes give 78 to 92\% with a mean of 82.2\%.
With this mean, 47 or more solved episodes out of 50 have a probability of 0.015, so the default episodes are easier than average.
This suggests that the PushT gap comes from the 50 default episodes, on which our setup is within one episode of the reported value.
Later evaluations of the released checkpoint agree.
The paper of the evaluation library reports 94\%~\cite{maes2026stableworldmodel}, and three draws that include the default one give 92.0\%~\cite{liu2026aimshort}.
A third-party model card\footnote{\url{https://huggingface.co/basilboy/epiwm}} reports 96\% with the released configuration, against 83.5\% and 84.6\% with 200 and 500 episodes.
On Reacher and Cube, the default episodes give 78.0\% and 68.0\%, below the reported 86\% and 74\%, so the draw does not explain these two gaps.
Other evaluations of the released checkpoints give 80.0\% on Reacher~\cite{liu2026aimshort}, and on Cube 68\% in the model card, 72\% in~\cite{maes2026stableworldmodel}, and 74.7\% in~\cite{liu2026aimshort}.
On Reacher, part of the failures comes from the start velocity, which one frame does not show (\cref{tab:s_rest}), and on Cube about one third of the episodes start solved (\cref{sec:s_cube}).

\paragraph{PushT.}
With 25-step goals, the block moves a median of 25 pixels and 11 degrees (\cref{tab:s_data}).
Latent $L_2$, \sfa, and the prior alone are then within 1.6 points of each other on our 500 episodes, with $p\ge0.52$ for every pair.
This setting does not separate the costs from imitation, which is why the main table uses 50-step goals on PushT.
Ours solves 97.2\%, with 80:9 against the prior and $p<10^{-14}$.
On the 50 default episodes, \sfa solves 94.0\%, the prior alone 82.0\%, and Ours 98.0\%.

\begin{table}[h]
\centering\footnotesize\setlength{\tabcolsep}{4pt}
\begin{tabular}{lcccc}
\toprule
Goal 25 steps ahead & TwoRoom & Reacher & PushT & Cube \\
\midrule
\lewm, reported~\cite{maes2026lewm} & 87 & 86 & 96 & 74 \\
\midrule
\multicolumn{5}{l}{\textbf{Released configuration, 50 episodes}} \\
\quad \lewm, latent $L_2$ & 86.0 & 78.0 & 94.0 & 68.0 \\
\midrule
\multicolumn{5}{l}{\textbf{Ten other draws, 500 episodes}} \\
\quad \lewm, latent $L_2$ & 87.6 & 81.6 & 82.2 & 65.2 \\
\quad \lewm, \sfa & 96.4 & 81.2 & 81.4 & 77.0 \\
\quad Prior only & 100.0 & 78.0 & 83.0 & 98.4 \\
\quad Ours & 100.0 & 87.0 & 97.2 & 94.6 \\
\bottomrule
\end{tabular}
\caption{The 25-step setting of \lewm (success, \%). Compare the second row with the first to check our setup, and with the third to see the effect of the evaluation episodes. The reported values are read from the bar chart of~\cite{maes2026lewm}.}
\label{tab:s_goal25}
\end{table}

\section{Budget on cross-trajectory goals}
Doubling the budget of the PushT \Cross setting from 200 to 400 steps raises Ours from 59.4\% to 66.6\% (52:16, $p=1.4{\times}10^{-5}$, 10 seeds), so part of the remaining gap on these goals is time, not planning quality.

\section{DINO-WM baseline}
The DINO-WM checkpoints released with \lewm are no longer downloadable, so we use third-party DINO-WM checkpoints trained on the \lewm data~\cite{oberweger2026pointcloud}.
For speed we run the DINO-WM predictor with PyTorch scaled dot-product attention; on 300 candidate plans its costs have a rank correlation of 0.9993 with the original attention.
In a fidelity check with the 25-step setting of \lewm (seed 1), the DINO-WM checkpoint solves 70.0\% of PushT episodes. The per-seed results in the code repository of the checkpoint authors~\cite{oberweger2026pointcloud} give 76.0$\pm$9.5\% over ten seeds (60--88\% per seed) for the same goal offset and budget.
DINO-WM uses the same CEM settings, start and goal states, and seeds 1--3 as the other rows.

\section{One plan selected by CEM}
\label{sec:s_audit}
\Cref{fig:s_audit} shows one plan that CEM selects with \lewm and the prior on an official PushT goal (seed 1); the audit of \cref{fig:audit} contains all 1350 such plans.
For each of the 5 action blocks, the top row shows the training frame whose latent is nearest to the predicted latent, and the bottom row the frame after replaying the plan from the true state in the simulator.
The predicted cost of the plan is 0.145; its true cost is 5.06.

\begin{figure}[t]
  \centering
  \includegraphics[width=\linewidth]{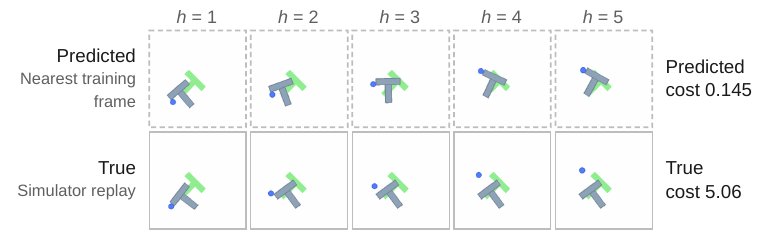}
  \caption{One plan that CEM selects (PushT, official goal). Top: training frame nearest to the predicted latent after each action block $h$. Bottom: simulator replay of the same plan. The green T is part of the PushT rendering at a fixed pose, not the goal of this episode.}
  \label{fig:s_audit}
\end{figure}

\section{Rollouts where Ours fails}
\label{sec:s_fail}
\Cref{fig:s_fail} shows two PushT episodes of evaluation seed 7 that no method solves (episodes 11 and 7), in the layout of \cref{fig:rollouts}.
In both, Ours moves the block close to the goal pose (30 and 33 pixels away at the end) but not within the success tolerance.
The frames come from the same rerun as \cref{fig:rollouts}; on these episodes all four methods have the same outcome as in \cref{tab:main}.
\Cref{fig:rollouts} shows episodes 23 (cross-trajectory goal) and 18 (start after 10 random actions) of the same seed; there, too, every method has the same outcome as in \cref{tab:main}.
In both figures, $t$ counts from the start of the episode; for P10, after the random actions.

\begin{figure*}[t]
  \centering
  \includegraphics[width=\textwidth]{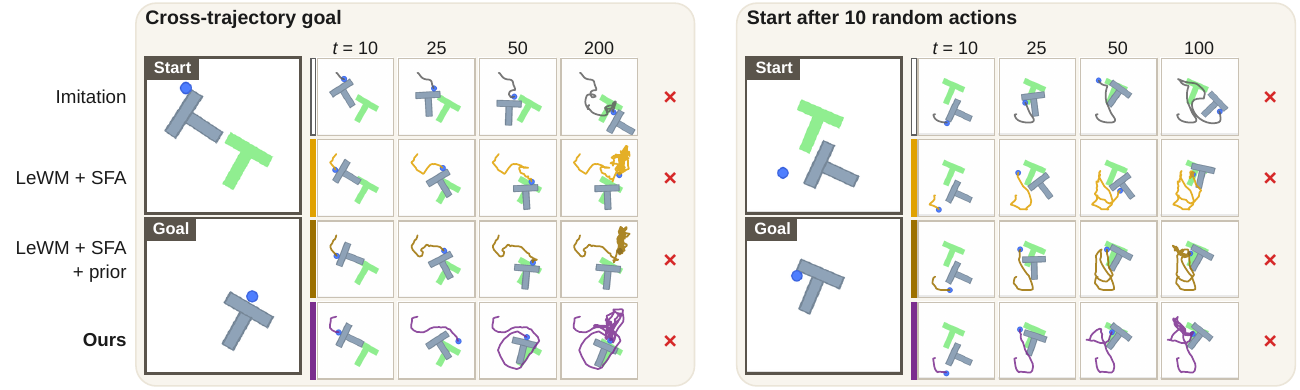}
  \caption{PushT rollouts of two episodes that Ours does not solve (left: cross-trajectory goal; right: start after 10 random actions). Layout as in \cref{fig:rollouts}; the green T is the goal pose of the block, and the line is the path of the agent up to $t$.}
  \label{fig:s_fail}
\end{figure*}

\section{Video}
\label{sec:s_video}
The ancillary file \texttt{video.mp4} of this arXiv submission shows three episodes.
The first clip is the far TwoRoom pair of \cref{fig:saturation}a, with the path that CEM executes under latent $L_2$ and under the \sfa cost.
The recorded agent positions are interpolated for display.
The second and third clips are the two PushT episodes of \cref{fig:rollouts}, one with a cross-trajectory goal and one with a start after 10 random actions.
They show Imitation, \lewm + \sfa, \lewm + \sfa + prior, and Ours side by side, with one environment step per video frame.
As in \cref{fig:rollouts}, the green T is the goal pose of the block, the line is the path of the agent, and a green frame marks a solved episode.
The simulator renders every PushT frame from the states of the rerun behind \cref{fig:rollouts}.

\section{Code}
\label{sec:s_code}
The code is available at \codeurl.
It covers the imitation prior, the \sfa cost, the on-policy rounds, and the five start--goal settings.
The file \texttt{README.md} maps the sections of the paper to the files and lists the commands.
The checkpoints, the data sets, the environments, and the CEM solver come from the \lewm release and are not part of the repository.
The baselines and the analysis scripts are not included.

\section{Imitation baselines}
\label{sec:s_imit}
\Cref{tab:s_imit} compares Ours with five imitation baselines, all executed without search.

\paragraph{Re-query rate.}
In the main table, imitation executes the mean of the prior for 25 steps and then queries the prior again, as the planner executes 25 steps of its plan before it replans.
Re-querying the prior after every action block (5 steps) helps imitation on PushT perturbed starts and cross-trajectory goals and on Reacher official and perturbed starts, where it then ties Ours; it hurts imitation on Cube and does not change TwoRoom.
Replanning Ours after every action block does not help it: on Reacher it loses 16--38 points (seeds 1--5), so the planner keeps 25 steps.

\paragraph{Same data.}
The main-table row ``Imitation with the data of Ours'' trains a prior as in \cref{sec:prior} (hindsight goals up to 75 steps on PushT and 50 elsewhere) on the training trajectories plus all executed planner trajectories of Ours (PushT: 10{,}574 trajectories from 9 rounds; other tasks: 3 rounds), with every environment step weighted equally (planner share: 33\% on PushT, 5--11\% elsewhere).
It is never significantly better than the prior.
Drawing half of the samples from the planner trajectories (equal mix) makes imitation worse on Reacher, Cube, and TwoRoom.
The distilled prior of Ours uses this equal mix with hindsight goals up to 200 (PushT) or 100 steps; it helps as a CEM initialization (\cref{tab:components}), not as a policy.

\begin{table*}[t]
\centering
\setlength{\tabcolsep}{2.4pt}
\renewcommand{\arraystretch}{1.05}
\resizebox{\textwidth}{!}{%
\begin{tabular}{lccccc@{\hspace{6pt}}ccccc@{\hspace{6pt}}ccccc@{\hspace{6pt}}ccccc}
\toprule
 & \multicolumn{5}{c}{PushT} & \multicolumn{5}{c}{Cube} & \multicolumn{5}{c}{Reacher} & \multicolumn{5}{c}{TwoRoom} \\
\cmidrule(lr){2-6}\cmidrule(lr){7-11}\cmidrule(lr){12-16}\cmidrule(lr){17-21}
Method & Off. & P3 & P10 & Cross & Far & Off. & P3 & P10 & Cross & Far & Off. & P3 & P10 & Cross & Far & Off. & P3 & P10 & Cross & Far \\
\midrule
Ours & 84.6 & 70.8 & 61.6 & 59.4 & 74.2 & 94.6 & 69.4 & 57.0 & 69.8 & 76.8 & 87.0 & 85.2 & 83.2 & 64.6 & 99.2 & 100.0 & 100.0 & 100.0 & 100.0 & 100.0 \\
\midrule
\multicolumn{21}{l}{\textit{Imitation (no search)}} \\
Prior, re-queried every 25 steps (main table) & 70.2 & 29.4 & 22.4 & 8.0 & 58.8 & 98.4$^{+}$ & 68.2$^{\circ}$ & 52.6 & 91.2$^{+}$ & 94.0$^{+}$ & 78.0 & 75.4 & 74.6 & 55.0 & 89.8 & 100.0$^{\circ}$ & 100.0$^{\circ}$ & 99.8$^{\circ}$ & 99.6$^{\circ}$ & 99.8$^{\circ}$ \\
Prior, re-queried every 5 steps & 70.2 & 44.6 & 33.6 & 13.0 & 60.4 & 92.8$^{\circ}$ & 65.4 & 50.0 & 84.8$^{+}$ & 88.4$^{+}$ & 87.4$^{\circ}$ & 87.0$^{\circ}$ & 85.4$^{\circ}$ & 55.2 & 90.8 & 99.6$^{\circ}$ & 99.8$^{\circ}$ & 99.8$^{\circ}$ & 99.8$^{\circ}$ & 99.8$^{\circ}$ \\
Prior recipe, same data as Ours, pooled (main table) & 69.8 & 30.2 & 20.8 & 8.2 & 54.8 & 98.4$^{+}$ & 70.0$^{\circ}$ & 52.2 & 87.8$^{+}$ & 93.8$^{+}$ & 78.6 & 75.6 & 74.2 & 57.4 & 87.6 & 99.4$^{\circ}$ & 99.4$^{\circ}$ & 99.2$^{\circ}$ & 95.0 & 97.6 \\
Prior recipe, same data as Ours, equal mix & 68.2 & 29.0 & 23.2 & 9.6 & 49.8 & 91.4 & 64.4 & 49.2 & 71.8$^{\circ}$ & 82.4$^{+}$ & 49.8 & 52.8 & 42.2 & 46.8 & 73.8 & 93.0 & 93.2 & 90.8 & 87.8 & 90.0 \\
Distilled prior of Ours & 67.6 & 25.6 & 22.0 & 6.6 & 51.8 & 92.4$^{\circ}$ & 65.0 & 49.8 & 73.0$^{\circ}$ & 81.8$^{+}$ & 37.6 & 35.8 & 33.2 & 35.4 & 63.4 & 84.2 & 87.0 & 84.4 & 79.0 & 85.8 \\
\midrule
Ours, replanning every 5 steps (seeds 1--5) & -- & -- & -- & -- & -- & -- & -- & -- & -- & -- & 48.4 & 50.4 & 52.0 & 50.8 & 75.6 & -- & -- & -- & -- & -- \\
\bottomrule
\end{tabular}}
\caption{\textbf{Imitation baselines} (success rate, \%; 10 evaluation seeds $\times$ 50 episodes unless noted). Against Ours: $^{+}$significantly better, $^{\circ}$no significant difference, unmarked: significantly worse (paired McNemar, $p<0.05$). The new rows ran on an RTX 3090, where a rerun of the prior re-queried every 25 steps differs from the main-table runs in 29 of 9{,}850 episodes.}
\label{tab:s_imit}
\end{table*}

\section{Multiple comparisons}
\label{sec:s_holm}
The paper calls a paired McNemar test significant at $p<0.05$ without correction.
\Cref{tab:s_holm} counts the significant cells of the main comparisons after Holm correction, over the five settings of each task and over all 20 cells.
Per task, no significant comparison changes.
Over all 20 cells, Ours stays significantly above the best other planner on PushT \Pthree, \Cross, \Far and Cube \Off (PushT \Off: $p=0.023$, Cube \Far: $p=0.010$ uncorrected), and \sfa stays significantly above latent $L_2$ in 13 of the 15 cells (PushT \Pten and Cube \Pthree drop).

\begin{table}[h]
\centering\footnotesize\setlength{\tabcolsep}{3pt}
\begin{tabular}{lccc}
\toprule
Comparison & Uncorr. & Holm (task) & Holm (all) \\
\midrule
Ours vs.\ best other planner & 6 / 0 & 6 / 0 & 4 / 0 \\
Ours vs.\ imitation (prior only) & 11 / 3 & 11 / 3 & 11 / 3 \\
Ours vs.\ same-data imitation & 13 / 3 & 13 / 3 & 13 / 3 \\
Ours vs.\ distilled prior only & 17 / 1 & 17 / 1 & 17 / 1 \\
\sfa vs.\ latent $L_2$ (no prior) & 15 / 0 & 15 / 0 & 13 / 0 \\
\bottomrule
\end{tabular}
\caption{Significant cells ($p<0.05$) out of 20, as first / second method better, before and after Holm correction over the five settings of each task or over all 20 cells (exact paired McNemar, 500 episodes per cell).}
\label{tab:s_holm}
\end{table}

\section{Distance from the training trajectories}
\label{sec:s_cov}
For \cref{fig:coverage}, a PushT state is $x=(a_x,a_y,b_x,b_y,\theta)$ (agent position, block position, block angle), and $d(x,x')=\lVert(a-a',\,b-b',\,57.3\cdot\mathrm{wrap}(\theta-\theta'))\rVert$, so that one pixel counts as much as one degree.
The distance of a start--goal pair from the data is $c(s,g)=\min_\tau\min_{i\le j}[d(s,\tau_i)+d(g,\tau_j)]$ over the 18{,}685 training trajectories: a training trajectory must pass near $s$ and later near $g$.
We compute it exactly over all 2.34M training states (a segmented cumulative minimum).
Goals are data states.
Starts are data states, except in \Pthree and \Pten, where we record the state after the random actions by rerunning the prior-only episodes; these reruns reproduce 985 of the 1000 per-episode outcomes of the main table.
\Off and \Far pairs lie on a training trajectory ($c=0$).
For them, the right panel of \cref{fig:coverage}b leaves out the trajectories of the start and of the goal.
The median distance is 28 pixels for \Pthree, 48 for \Pten, and 71 for \Cross; for \Off and \Far, the median distance to the other trajectories is 7.5 pixels.
\Cref{tab:s_cov} adds the distilled prior and latent $L_2$, and splits the bins by setting.
The trend holds inside the perturbed and cross-trajectory settings, so it is not only a difference between settings.

\begin{table}[t]
\centering\footnotesize\setlength{\tabcolsep}{2.2pt}
\begin{tabular}{llrcccccc}
\toprule
 & $c$ (px) & $n$ & Prior & Dist. & $L_2$ & \sfa & +Prior & Ours \\
\midrule
All & 0 & 1000 & 64.5 & 59.7 & 31.5 & 41.7 & 54.7 & 79.4 \\
 & $<$10 & 99 & 55.6 & 53.5 & 40.4 & 53.5 & 58.6 & 82.8 \\
 & 10--20 & 170 & 40.6 & 34.1 & 33.5 & 42.9 & 57.1 & 71.2 \\
 & 20--40 & 401 & 25.2 & 22.4 & 29.2 & 35.2 & 50.1 & 73.8 \\
 & 40--80 & 522 & 10.9 & 10.9 & 19.3 & 26.2 & 43.9 & 63.6 \\
 & $\ge$80 & 308 & 5.5 & 4.2 & 8.1 & 14.0 & 23.4 & 41.6 \\
\midrule
P3+P10 & $<$10 & 91 & 56.0 & 53.8 & 42.9 & 54.9 & 58.2 & 83.5 \\
 & 10--20 & 143 & 41.3 & 36.4 & 36.4 & 43.4 & 56.6 & 69.2 \\
 & 20--40 & 328 & 26.5 & 24.7 & 30.2 & 36.6 & 50.0 & 73.2 \\
 & 40--80 & 337 & 13.6 & 13.6 & 21.4 & 27.3 & 42.4 & 61.1 \\
 & $\ge$80 & 101 & 15.8 & 9.9 & 16.8 & 19.8 & 27.7 & 40.6 \\
\midrule
Cross & 10--20 & 27 & 37.0 & 22.2 & 18.5 & 40.7 & 59.3 & 81.5 \\
 & 20--40 & 73 & 19.2 & 12.3 & 24.7 & 28.8 & 50.7 & 76.7 \\
 & 40--80 & 185 & 5.9 & 5.9 & 15.7 & 24.3 & 46.5 & 68.1 \\
 & $\ge$80 & 207 & 0.5 & 1.4 & 3.9 & 11.1 & 21.3 & 42.0 \\
\midrule
Off+Far, & $<$10 & 601 & 83.0 & 76.9 & 25.0 & 41.1 & 56.1 & 81.5 \\
other & 10--20 & 174 & 56.9 & 48.9 & 32.8 & 37.9 & 54.0 & 79.9 \\
traj. & 20--40 & 99 & 35.4 & 28.3 & 46.5 & 54.5 & 60.6 & 78.8 \\
 & 40--80 & 92 & 9.8 & 17.4 & 47.8 & 40.2 & 47.8 & 70.7 \\
 & $\ge$80 & 34 & 8.8 & 17.6 & 52.9 & 38.2 & 35.3 & 64.7 \\
\bottomrule
\end{tabular}
\caption{PushT success (\%) by distance $c$ from the training trajectories. Prior / Dist.: the prior / the distilled prior alone (imitation); $L_2$, \sfa: \lewm without a prior; +Prior: \lewm with \sfa planning from the prior. Paired against the prior (rows ``All''), \sfa without a prior is not different for $0<c<20$ pixels ($p\ge0.71$) and better from 20 pixels on ($p\le0.002$); Ours is better in every bin of the table ($p\le0.002$) except the first bin of Off+Far (81.5 vs.\ 83.0, $p=0.53$).}
\label{tab:s_cov}
\end{table}

\section{SFA cost for DINO-WM planning}
\label{sec:s_dino_plan}
We build the \sfa cost for DINO-WM as in \cref{sec:s_dino_sat}: tokens average-pooled to a $4\times4$ grid, the top 512 principal components, and the slow basis of \cref{sec:sfa}, fitted on the training frames of each task (19.0k--19.6k frames, the same as for \lewm).
The 512 components keep 99.0\% (PushT), 99.9\% (TwoRoom), 99.4\% (Reacher), and 97.7\% (Cube) of the variance of the pooled tokens.
The planner, its settings, the checkpoints, and the episodes are those of the DINO-WM row of \cref{tab:main}; only the cost changes.
On PushT, DINO-WM with its own cost ran on an RTX 6000D and with \sfa on an RTX 3090; on the other tasks both ran on an RTX 3090.
The \lewm reference rows come from the RTX 6000D runs of the main table (seeds 1--3 of 10); on Reacher, an RTX 3090 rerun of \lewm with \sfa reproduces 498 of 500 episodes.

\Cref{tab:s_dino_plan} shows that \sfa improves DINO-WM in all five PushT settings.
With \sfa, DINO-WM is also better than \lewm with \sfa on official, P10, and far PushT goals, but it stays below Ours in every setting.
On the other tasks (\cref{tab:s_dino_plan3}), \sfa helps DINO-WM mainly on cross-trajectory goals (TwoRoom 14:0, Cube 26:6); on Cube it also helps on official and far goals, and on Reacher no difference is significant.
No cell is significantly worse with \sfa.
With \sfa, DINO-WM is significantly below \lewm with \sfa only on Reacher cross-trajectory goals (52.0\% vs.\ 62.0\%, 3:18).

\begin{table}[t]
\centering\footnotesize\setlength{\tabcolsep}{2.4pt}
\begin{tabular}{lccccc}
\toprule
PushT, seeds 1--3 & Off. & P3 & P10 & Cross & Far \\
\midrule
DINO-WM (token MSE) & 36.7 & 25.3 & 22.0 & 15.3 & 20.7 \\
DINO-WM + \sfa & 65.3 & 50.7 & 44.7 & 25.3 & 44.7 \\
\quad Pairs vs.\ MSE & 49:6 & 44:6 & 39:5 & 20:5 & 38:2 \\
\quad $p$ & 2e-9 & 3e-8 & 1e-7 & 0.004 & 1e-9 \\
\midrule
\lewm + \sfa & 50.7 & 40.0 & 34.0 & 19.3 & 27.3 \\
\quad $p$ vs.\ DINO-WM + \sfa & 0.008 & 0.056 & 0.036 & 0.18 & 5e-4 \\
Ours & 82.7 & 72.0 & 60.7 & 58.7 & 76.0 \\
\bottomrule
\end{tabular}
\caption{The \sfa cost on DINO-WM (success, \%; seeds 1--3, the same 150 episodes in every row; ``$a$:$b$'' = episodes solved only with \sfa : only with the token MSE; exact McNemar).}
\label{tab:s_dino_plan}
\end{table}

\begin{table*}[t]
\centering\footnotesize\setlength{\tabcolsep}{2.4pt}
\begin{tabular}{llccccc}
\toprule
 & Seeds 1--3 & Off. & P3 & P10 & Cross & Far \\
\midrule
TwoRoom & DINO-WM (token MSE) & 100.0 & 100.0 & 100.0 & 82.7 & 95.3 \\
 & DINO-WM + \sfa & 100.0 & 100.0 & 100.0 & 92.0 & 98.0 \\
 & \quad Pairs vs.\ MSE ($p$) & 0:0 & 0:0 & 0:0 & 14:0 (1e-4) & 4:0 (0.13) \\
 & \lewm + \sfa & 98.0 & 100.0 & 99.3 & 94.0 & 98.7 \\
\midrule
Reacher & DINO-WM (token MSE) & 79.3 & 78.0 & 74.7 & 46.7 & 99.3 \\
 & DINO-WM + \sfa & 80.0 & 81.3 & 74.7 & 52.0 & 98.7 \\
 & \quad Pairs vs.\ MSE ($p$) & 20:19 (1) & 26:21 (0.56) & 24:24 (1) & 12:4 (0.077) & 1:2 (1) \\
 & \lewm + \sfa & 85.3 & 82.7 & 76.7 & 62.0 & 98.0 \\
\midrule
Cube & DINO-WM (token MSE) & 70.0 & 56.0 & 48.0 & 33.3 & 43.3 \\
 & DINO-WM + \sfa & 77.3 & 60.0 & 49.3 & 46.7 & 54.0 \\
 & \quad Pairs vs.\ MSE ($p$) & 18:7 (0.043) & 9:3 (0.15) & 2:0 (0.5) & 26:6 (5e-4) & 21:5 (0.002) \\
 & \lewm + \sfa & 74.0 & 55.3 & 47.3 & 54.7 & 58.7 \\
\bottomrule
\end{tabular}
\caption{The \sfa cost on DINO-WM for TwoRoom, Reacher, and Cube (success, \%; seeds 1--3, the same 150 episodes in every row; ``$a$:$b$'' = episodes solved only with \sfa : only with the token MSE, exact McNemar $p$ in brackets). \lewm + \sfa: official predictor, no prior.}
\label{tab:s_dino_plan3}
\end{table*}

\section{Saturation in the DINO-WM latent}
\label{sec:s_dino_sat}
We repeat the TwoRoom probe of \cref{sec:saturation} on the latent of DINO-WM~\cite{zhou2025dinowm}, with the third-party TwoRoom checkpoint~\cite{oberweger2026pointcloud}.
This latent is the set of frozen DINOv2 ViT-S/14 patch tokens ($196\times384$), and DINO-WM plans with their mean squared error.
For an \sfa cost on this latent, we average-pool the tokens to a $4\times4$ grid, keep the top 512 principal components, and fit the slow basis of \cref{sec:sfa} on the same 19k training frames as for \lewm.
\Cref{tab:s_dino_sat} measures both latents on the same 1882 agent positions.
The DINO-WM latent saturates later than the \lewm latent, but it is 90\% saturated at 70 pixels, and far TwoRoom goals are 175--250 pixels away.
In both latents, the slow directions do not saturate.
Near the agent, the \sfa distance of DINO-WM orders the positions less well than its token distance (Spearman 0.73 vs.\ 0.88 within 125 pixels).

\begin{table}[t]
\centering\footnotesize\setlength{\tabcolsep}{3pt}
\begin{tabular}{llcccc}
\toprule
Latent & Distance & 50\% & 90\% & $\rho$ & $\rho_{\le125}$ \\
\midrule
\lewm & $L_2$ & 10 & 30 & 0.25 & 0.17 \\
\lewm & \sfa & 120 & 280 & 0.96 & 0.87 \\
\midrule
DINO-WM & Token MSE & 20 & 70 & 0.70 & 0.88 \\
DINO-WM & Pooled $4\times4$ & 30 & 100 & 0.77 & 0.90 \\
DINO-WM & \sfa & 150 & 300 & 0.92 & 0.73 \\
\bottomrule
\end{tabular}
\caption{Saturation on TwoRoom. 50\% / 90\%: geodesic distance (pixels) at which the mean latent distance reaches 50\% / 90\% of its maximum. $\rho$: Spearman correlation with the geodesic distance over all pairs; $\rho_{\le125}$: over pairs within 125 pixels. The agent position is linearly decodable from both latents ($R^2$ 0.992 for \lewm, 0.999 for DINO-WM).}
\label{tab:s_dino_sat}
\end{table}

{\small
\section*{Additional references}
Other citations refer to the references of the paper.
\begin{list}{}{\setlength{\leftmargin}{2.2em}\setlength{\labelwidth}{1.9em}\setlength{\labelsep}{0.3em}\setlength{\itemsep}{0.2em}\setlength{\parsep}{0pt}}
\item[{[S1]}] Edwin B. Wilson. Probable inference, the law of succession, and statistical inference. \emph{Journal of the American Statistical Association}, 22(158):209--212, 1927.
\item[{[S2]}] Rishabh Agarwal, Max Schwarzer, Pablo Samuel Castro, Aaron Courville, and Marc G. Bellemare. Deep reinforcement learning at the edge of the statistical precipice. In \emph{NeurIPS}, 2021.
\end{list}
}

\fi

\end{document}